\pdfoutput=1
\documentclass[10pt,a4paper,onecolumn,logo,copyright]{nvidiatechreport}
\usepackage[numbers,sort&compress]{natbib}
\usepackage{algorithm,algorithmic}
\usepackage{float}
\usepackage{placeins}
\usepackage{tikz}
\usetikzlibrary{arrows.meta}
\usepackage{xurl}
\graphicspath{{figures/}}

\definecolor{okgreen}{HTML}{336600}
\definecolor{badred}{HTML}{A12B23}

\newcommand{\sg}{\operatorname{sg}}
\newcommand{\replaynote}[1]{\hfill\textcolor{tablenote}{\footnotesize$\triangleright$~\textit{#1}}}
\newcommand{\method}{Sparse A-STE}
\newcommand{\papertitle}{Beyond Bitwise Consistency: Sparse Activation Replay for Heterogeneous LLM Training}
\title{Beyond Bitwise Consistency\\
{\fontsize{15}{18}\selectfont Sparse Activation Replay for Heterogeneous LLM Training}}

\author[1,*]{Yan Bai}
\author[2,*]{Lingrui Mei}
\author[1]{Simiao Zhang}
\affil[1]{NVIDIA}
\affil[2]{University of Chinese Academy of Sciences}
\fancypagestyle{authorpage}[firststyle]{%
  \fancyfoot[R]{\footerfont\textsuperscript{*}\,Equal contribution}%
}
\hypersetup{
  pdftitle={\papertitle},
  pdfauthor={Yan Bai, Lingrui Mei, Simiao Zhang},
  pdfsubject={NVIDIA Technical Report}
}

\definecolor{replayblue}{HTML}{0072B2}
\definecolor{replayorange}{HTML}{BD5100}
\definecolor{packgreen}{HTML}{007B5C}
\definecolor{tablegroup}{HTML}{F0F2F5}
\colorlet{tablenote}{black!68}
\newcolumntype{L}{>{\raggedright\arraybackslash}X}
\newcolumntype{N}[1]{>{\centering\arraybackslash}p{#1}}
\newcommand{\datatablesetup}{%
  \footnotesize
  \setlength{\tabcolsep}{3pt}%
  \setlength{\aboverulesep}{0.3ex}%
  \setlength{\belowrulesep}{0.45ex}%
  \setlength{\cmidrulekern}{0.35em}%
  \renewcommand{\arraystretch}{1.08}%
}
\newcommand{\tbgroup}[2]{\rowcolor{tablegroup}\multicolumn{#1}{l}{\textit{#2}}\\}
\newcommand{\tbsep}{\specialrule{\cmidrulewidth}{0.35ex}{0.35ex}}
\newcommand{\tbin}{\hspace*{0.75em}}
\newcommand{\tbfocus}{\rowcolor{replayblue!9}}
\newcommand{\tbkey}[1]{{\fontseries{b}\selectfont #1}}
\newcommand{\estse}[3][\small]{%
  \mbox{#2\hspace{0.25em}{#1\mdseries\color{tablenote}$\pm$\,#3}}}
\newcommand{\tbpair}[2]{\estse[\scriptsize]{$#1$}{#2}}
\newcommand{\tbpositive}[2]{\cellcolor{replayblue!7}\estse[\scriptsize]{\textcolor{replayblue}{$\mathbf{#1}$}}{#2}}
\newcommand{\tbref}[1]{\textcolor{tablenote}{#1}}
\newcommand{\tbnote}[1]{\par\vspace{2pt}\noindent{\scriptsize\raggedright\color{tablenote}#1\par}}
\newlength{\tbwidth}
\newcommand{\tbnum}[2]{\settowidth{\tbwidth}{#1}\makebox[\tbwidth][r]{#2}}
\renewcommand{\topfraction}{0.68}

\renewcommand{\textfraction}{0.18}

\newcommand{\rowscross}{%
\tbgroup{10}{Recurrent blocks, shared keys and values, or multiple residual streams}
Nemotron 3 Nano & Math & 0.049 & \apkey{0.026} & \apcell{replayblue}{11}{\tbpair{+0.006}{0.0004}} & \apcell{replayblue}{11}{\tbpair{+0.011}{0.002}} & 0.050 & \apkey{0.024} & \apcell{replayblue}{11}{\tbpair{+0.006}{0.0004}} & \apcell{replayblue}{11}{\tbpair{+0.010}{0.001}} \\
 & Code & 0.082 & \apkey{0.047} & \apcell{replayblue}{11}{\tbpair{+0.004}{0.0005}} & \apcell{replayblue}{11}{\tbpair{+0.010}{0.005}} & 0.077 & \apkey{0.042} & \apcell{replayblue}{11}{\tbpair{+0.004}{0.0004}} & \apcell{replayblue}{11}{\tbpair{+0.016}{0.004}} \\
\tbsep
Gemma 4 E4B-it & Math & 0.620 & \apkey{0.085} & \apcell{replayblue}{11}{\tbpair{+0.141}{0.023}} & \apcell{replayblue}{11}{\tbpair{+0.546}{0.089}} & 0.786 & \apkey{0.089} & \apcell{replayblue}{11}{\tbpair{+0.141}{0.030}} & \apcell{replayblue}{11}{\tbpair{+0.493}{0.128}} \\
 & Code & 0.178 & \apkey{0.066} & \apcell{replayblue}{11}{\tbpair{+0.020}{0.010}} & \apcell{replayblue}{11}{\tbpair{+0.704}{0.107}} & 0.131 & \apkey{0.072} & \apcell{replayblue}{11}{\tbpair{+0.022}{0.009}} & \apcell{replayblue}{11}{\tbpair{+1.138}{0.426}} \\
\tbsep
Qwen4-35B-A3B & Math & 0.102 & \apkey{0.051} & \apcell{replayblue}{11}{\tbpair{+0.025}{0.003}} & \tbpair{-0.002}{0.003} & 0.102 & \apkey{0.051} & \apcell{replayblue}{11}{\tbpair{+0.025}{0.004}} & \tbpair{-0.001}{0.002} \\
 & Code & 0.149 & \apkey{0.048} & \apcell{replayblue}{11}{\tbpair{+0.081}{0.015}} & \tbpair{-0.009}{0.006} & 0.159 & \apkey{0.046} & \apcell{replayblue}{11}{\tbpair{+0.080}{0.014}} & \apcell{replayorange}{11}{\tbpair{-0.021}{0.012}} \\
\tbgroup{10}{Dense and mixture-of-experts controls within Qwen3 and Qwen3.5}
Qwen3.5-9B & Math & 0.056 & \apkey{0.023} & \apcell{replayblue}{11}{\tbpair{+0.017}{0.002}} & \apcell{replayblue}{11}{\tbpair{+0.007}{0.002}} & 0.055 & \apkey{0.027} & \apcell{replayblue}{11}{\tbpair{+0.016}{0.002}} & \tbpair{+0.005}{0.003} \\
 & Code & 0.158 & \apkey{0.041} & \apcell{replayblue}{11}{\tbpair{+0.084}{0.013}} & \tbpair{+0.001}{0.007} & 0.214 & \apkey{0.032} & \apcell{replayblue}{11}{\tbpair{+0.122}{0.032}} & \tbpair{-0.010}{0.008} \\
\tbsep
Qwen3.5-35B-A3B & Math & 0.064 & \apkey{0.037} & \apcell{replayblue}{11}{\tbpair{+0.015}{0.004}} & \tbpair{+0.004}{0.003} & 0.065 & \apkey{0.035} & \apcell{replayblue}{11}{\tbpair{+0.016}{0.004}} & \tbpair{+0.004}{0.003} \\
 & Code & 0.076 & \apkey{0.024} & \apcell{replayblue}{11}{\tbpair{+0.026}{0.007}} & \apcell{replayblue}{11}{\tbpair{+0.027}{0.006}} & 0.091 & \apkey{0.023} & \apcell{replayblue}{11}{\tbpair{+0.041}{0.013}} & \apcell{replayblue}{11}{\tbpair{+0.084}{0.052}} \\
\tbsep
Qwen3-8B & Math & 0.072 & \apkey{0.038} & \apcell{replayblue}{11}{\tbpair{+0.017}{0.005}} & \apcell{replayblue}{11}{\tbpair{+0.015}{0.003}} & 0.073 & \apkey{0.039} & \apcell{replayblue}{11}{\tbpair{+0.016}{0.004}} & \apcell{replayblue}{11}{\tbpair{+0.015}{0.002}} \\
 & Code & 0.036 & \apkey{0.025} & \apcell{replayblue}{11}{\tbpair{+0.006}{0.001}} & \apcell{replayblue}{11}{\tbpair{+0.227}{0.160}} & 0.043 & \apkey{0.021} & \apcell{replayblue}{11}{\tbpair{+0.006}{0.001}} & \apcell{replayblue}{11}{\tbpair{+0.231}{0.161}} \\
\tbsep
Qwen3-30B-A3B & Math & 0.069 & \apkey{0.028} & \apcell{replayblue}{11}{\tbpair{+0.012}{0.002}} & \apcell{replayblue}{11}{\tbpair{+0.032}{0.003}} & 0.069 & \apkey{0.030} & \apcell{replayblue}{11}{\tbpair{+0.016}{0.005}} & \apcell{replayblue}{11}{\tbpair{+0.032}{0.003}} \\
 & Code & 0.046 & \apkey{0.028} & \apcell{replayblue}{11}{\tbpair{+0.005}{0.001}} & \apcell{replayblue}{11}{\tbpair{+0.039}{0.004}} & 0.043 & \apkey{0.030} & \apcell{replayblue}{11}{\tbpair{+0.006}{0.001}} & \apcell{replayblue}{11}{\tbpair{+0.034}{0.005}} \\
}

\newcommand{\rowstrajectory}{%
\tbgroup{12}{B200 $\to$ H100}
Qwen4 & 55.08 & 54.92 & \tbpair{-0.16}{0.60} & 10.60 & 5.88 & \tbpositive{4.72}{0.29} & \tbpositive{76.7}{2.0} & 127 & \tbpositive{73.7}{2.1} & 127 & \tbpair{-2.6}{2.3} \\
Nemotron~3 & 19.89 & 20.18 & \tbpair{0.29}{0.17} & 11.95 & 7.44 & \tbpositive{4.52}{0.16} & \tbpositive{28.6}{3.3} & 128 & \tbpositive{20.6}{4.5} & 123 & \tbpair{-0.1}{0.8} \\
Gemma~4 & 6.67 & 6.67 & $0$ & 6.67 & 4.02 & \tbpositive{2.65}{0.31} & \tbpositive{87.4}{2.2} & 128 & \tbpositive{60.6}{5.2} & 115 & \tbpair{4.8}{10.0} \\
\tbgroup{12}{H100 $\to$ B200}
Qwen4 & 53.93 & 52.94 & \tbpair{-0.99}{0.58} & 10.73 & 6.04 & \tbpositive{4.69}{0.30} & \tbpositive{77.4}{2.8} & 128 & \tbpositive{74.9}{3.3} & 128 & \tbpair{0.9}{3.0} \\
Nemotron~3 & 20.26 & 20.34 & \tbpair{0.08}{0.19} & 12.30 & 7.65 & \tbpositive{4.65}{0.16} & \tbpositive{23.1}{1.4} & 128 & \tbpositive{17.3}{5.1} & 123 & \tbpair{1.1}{1.3} \\
Gemma~4 & 6.20 & 6.20 & $0$ & 6.20 & 3.92 & \tbpositive{2.28}{0.26} & \tbpositive{86.4}{1.6} & 127 & \tbpositive{63.5}{5.4} & 110 & \tbpair{-4.1}{4.4} \\
}

\newcommand{\rowsgrad}{%
Native & 0.1042 & 0.2112 & \tbref{--} & \tbref{--} & 0.1042 & 0.2137 & \tbref{--} & \tbref{--} \\
Routes & 0.0306 & 0.0689 & \tbref{--} & \tbref{--} & 0.0289 & 0.0663 & \tbref{--} & \tbref{--} \\
\tbsep
Layer 40 & 0.0138 & 0.0550 & 0.0239 & 0.0598 & 0.0164 & 0.0549 & 0.0231 & 0.0612 \\
Late five & 0.0138 & 0.0468 & 0.0239 & 0.0562 & 0.0164 & 0.0460 & 0.0231 & 0.0571 \\
\apkey{Even five} & 0.0138 & \apcell{replayblue}{12}{\apkey{0.0287}} & 0.0239 & \apcell{replayblue}{12}{\apkey{0.0568}} & 0.0164 & \apcell{replayblue}{12}{\apkey{0.0292}} & 0.0231 & \apcell{replayblue}{12}{\apkey{0.0591}} \\
Layers 1--40 & 0.0138 & 0.0260 & 0.0239 & 0.0495 & 0.0164 & 0.0249 & 0.0231 & 0.0513 \\
\tbsep
Layer 48 & \apcell{packgreen}{10}{\textcolor{packgreen}{\tbkey{0.0000}}} & 0.0616 & 0.0087 & 0.0629 & \apcell{packgreen}{10}{\textcolor{packgreen}{\tbkey{0.0000}}} & 0.0631 & 0.0086 & 0.0644 \\
Layers 1--48 & \apcell{packgreen}{10}{\textcolor{packgreen}{\tbkey{0.0000}}} & 0.0180 & 0.0087 & 0.0442 & \apcell{packgreen}{10}{\textcolor{packgreen}{\tbkey{0.0000}}} & 0.0183 & 0.0086 & 0.0436 \\
}

\newcommand{\rowsanchors}{%
Nemotron 3 Nano & Mamba MoE & 43/52 & 6 & $39\to\mathbf{9}$ & \aplayer{9}\,\aplayer{17}\,\aplayer{26}\,\aplayer{34}\,\apterm{43} & \aplayer{22}\,\apterm{43} & \aplayer{39}\,\aplayer{40}\,\aplayer{41}\,\aplayer{42}\,\apterm{43} & 26.25 \\
Gemma 4 E4B-it & Shared KV & 22/42 & 22 & $18\to\mathbf{5}$ & \aplayer{4}\,\aplayer{9}\,\aplayer{13}\,\aplayer{18}\,\apterm{22} & \aplayer{11}\,\apterm{22} & \aplayer{18}\,\aplayer{19}\,\aplayer{20}\,\aplayer{21}\,\apterm{22} & 25.00 \\
Qwen4-35B-A3B & 4-stream MoE & 33/40 & 8 & $29\to\mathbf{7}$ & \aplayer{7}\,\aplayer{13}\,\aplayer{20}\,\aplayer{26}\,\apterm{33} & \aplayer{17}\,\apterm{33} & \aplayer{29}\,\aplayer{30}\,\aplayer{31}\,\aplayer{32}\,\apterm{33} & 80.00 \\
\tbsep
Qwen3.5-9B & Dense hybrid & 27/32 & 6 & $23\to\mathbf{6}$ & \aplayer{5}\,\aplayer{11}\,\aplayer{16}\,\aplayer{22}\,\apterm{27} & \aplayer{14}\,\apterm{27} & \aplayer{23}\,\aplayer{24}\,\aplayer{25}\,\aplayer{26}\,\apterm{27} & 40.00 \\
Qwen3.5-35B-A3B & MoE hybrid & 33/40 & 8 & $29\to\mathbf{7}$ & \aplayer{7}\,\aplayer{13}\,\aplayer{20}\,\aplayer{26}\,\apterm{33} & \aplayer{17}\,\apterm{33} & \aplayer{29}\,\aplayer{30}\,\aplayer{31}\,\aplayer{32}\,\apterm{33} & 20.00 \\
Qwen3-8B & Dense & 30/36 & 30 & $26\to\mathbf{6}$ & \aplayer{6}\,\aplayer{12}\,\aplayer{18}\,\aplayer{24}\,\apterm{30} & \aplayer{15}\,\apterm{30} & \aplayer{26}\,\aplayer{27}\,\aplayer{28}\,\aplayer{29}\,\apterm{30} & 40.00 \\
Qwen3-30B-A3B & MoE & 40/48 & 40 & $36\to\mathbf{8}$ & \aplayer{8}\,\aplayer{16}\,\aplayer{24}\,\aplayer{32}\,\apterm{40} & \aplayer{20}\,\apterm{40} & \aplayer{36}\,\aplayer{37}\,\aplayer{38}\,\aplayer{39}\,\apterm{40} & 20.00 \\
}

\newcommand{\rowseffects}{%
B200$\to$H100 & BF16 & \apcell{replayblue}{11}{\tbpair{+0.040}{0.005}} & \apcell{replayblue}{11}{\tbpair{+0.026}{0.002}} & \apcell{replayblue}{11}{\tbpair{+0.018}{0.002}} & \tbpair{0.000}{0.000} \\
 & INT8 & \apcell{replayblue}{11}{\tbpair{+0.012}{0.004}} & \tbpair{+0.003}{0.002} & \tbpair{-0.001}{0.002} & \tbpair{0.057}{0.001} \\
\tbsep
H100$\to$B200 & BF16 & \apcell{replayblue}{11}{\tbpair{+0.037}{0.003}} & \apcell{replayblue}{11}{\tbpair{+0.026}{0.003}} & \apcell{replayblue}{11}{\tbpair{+0.017}{0.002}} & \tbpair{0.000}{0.000} \\
 & INT8 & \tbpair{+0.007}{0.004} & \tbpair{+0.002}{0.002} & \tbpair{-0.002}{0.002} & \tbpair{0.059}{0.001} \\
}

\begin{document}
\raggedbottom
\setlength{\parskip}{.34\baselineskip plus .6pt minus .4pt}
\clubpenalty=8000
\widowpenalty=8000
\begin{abstract}
In reinforcement learning for language models, a sampler and a trainer can agree on the probability of every token in a response yet produce different policy gradients. We show how this discrepancy arises when the same output gradient propagates through different intermediate states. We introduce \emph{sparse activation replay with straight-through estimation} (\method{}), which lets the trainer reuse selected sampler states as anchors without changing its kernels. On a 30B-parameter model, evenly spacing four interior anchors rather than clustering them reduces mean policy-gradient error relative to dense replay \textbf{sixfold}, from 10.78\% to 1.79\%, at identical loss and communication cost. Spacing lowers mean query-gradient error in all 28 comparisons across seven decoders. With INT3 rollouts, we add five compressed states per token to truncated importance sampling and router replay. At step~60, mean screened DAPO accuracy across three shuffles rises by \textbf{8.47 percentage points} with spacing and \textbf{12.50} with clustering. Spacing gives more faithful gradients, yet clustering leads at this checkpoint.
\end{abstract}
\maketitle
\thispagestyle{authorpage}

\section{Introduction}
\label{sec:intro}

Two engines process the same response during reinforcement learning (RL) for language models: the sampler generates it token by token, and the trainer scores it in parallel~\cite{sheng2024hybridflow,xi2026jetrl,zhong2025streamrl}. Coordinating arithmetic across GPUs can make these passes agree bit for bit~\cite{guo2026zeromismatch,vllm2026bitwise,zhu2026unimatch}. With different kernels, hidden states can diverge even at identical weights~\cite{he2025nondeterminism}. Truncated importance sampling (TIS) and score centering adjust the logit gradient~\cite{yao2025tis,scorecentering2026}, while router replay (R3) restores expert choices~\cite{zheng2025r3}. The selected expert can still receive a different input.

\begin{figure}[!b]
\centering
\includegraphics[width=\linewidth]{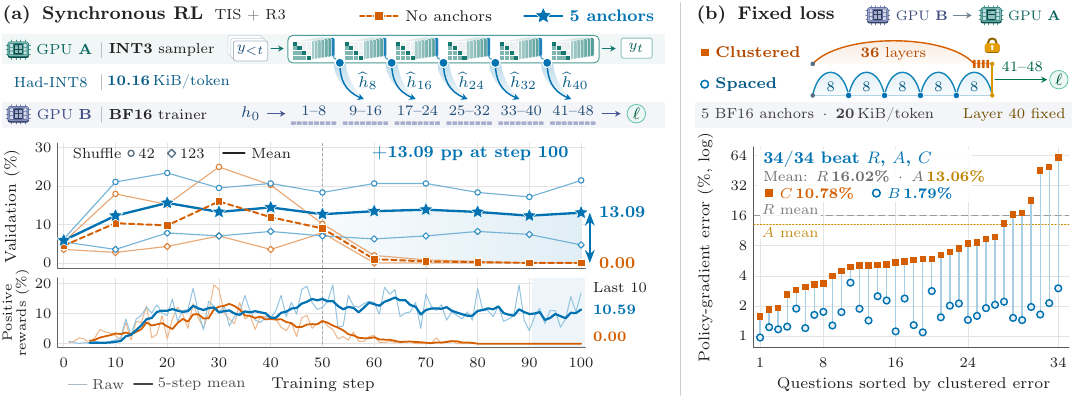}
\caption{\textbf{Online accuracy and gradient fidelity measure different effects of replay.} (a) At step~100, raw DAPO accuracy averages 13.09\% with five anchors and zero without (thin lines: shuffles; thick lines: means). Only shuffle~42 retains a screened gain; prefix caching differed (Section~\ref{sec:int3online}). (b) Relative to dense BF16 replay, spacing reduces gradient error on all 34 questions compared with routes alone ($R$), a terminal anchor ($A$) or clustering ($C$). GPUs A and B are H200 and B200.}
\label{fig:showcase}
\end{figure}

We introduce \method{}, which divides the decoder into blocks at selected layers. The sampler sends the outputs of these layers as \emph{anchors}. At each anchor, the trainer uses the sampler's value in the forward pass and propagates the incoming gradient through its own block in the backward pass.

To isolate the effect of anchor placement, we hold the response and the last anchor fixed. Once this anchor supplies every input to the remaining layers, moving earlier anchors cannot change the loss. It can still change the gradient: for one token, a linear layer's weight gradient is the outer product of the incoming derivative and the layer input. On Qwen3-30B-A3B-Base~\cite{yang2025qwen3}, we keep the anchor at layer~40 and either space four earlier anchors evenly or cluster them just before layer~40. Spacing brings the full policy gradient closer to dense replay~\cite{samplerreplay2026} on all 34 mixed-reward questions (Figure~\ref{fig:showcase}b). Across seven decoders, spacing reduces mean query-gradient error by 7.5--79.1\% depending on the task, model and transfer direction. It also brings query gradients closer to those of the cached sampler on 709 of 768 trajectories (Section~\ref{sec:cachecheck}).

We then test whether better gradient fidelity predicts higher accuracy in online training. In the 100-step study (Figure~\ref{fig:showcase}a), the gain from replay persisted after screening on only one of two shuffles. We therefore compared both layouts under matched training conditions with prefix caching disabled. At a cost of 10.16\,KiB per token for five Hadamard-rotated INT8 (Had-INT8) anchors, both layouts improved on TIS and R3 alone on average at step~60. Spacing led on all three shuffles at step~40, but clustering led on two at step~60 (Figure~\ref{fig:closedloop}).

\section{Output and Gradient Fidelity}
\label{sec:motivation}

\subsection{From Action Probabilities to Parameter Gradients}

Given a token history, let $q$ and $p_\theta$ denote the sampler and trainer distributions. For a sampled token $y$ with advantage $A$, truncated importance sampling (TIS) with cap two~\cite{yao2025tis} gives
\begin{equation}
 w=\sg\!\left(\min\!\left\{2,\frac{p_\theta(y)}{q(y)}\right\}\right),\qquad
 \ell=-A\,w\log p_\theta(y),\qquad
 \nabla_z\ell=A\,w\,(p_\theta-e_y),
 \label{eq:tis}
\end{equation}
where $\sg$ stops the gradient, $z$ denotes the trainer logits and $e_y$ is the one-hot vector for $y$. Matching the probability of the sampled token fixes its weight $w$, and matching the full distribution fixes the entire vector $\nabla_z\ell$ that the trainer propagates through the decoder.

For a fixed batch, let $v_X$ denote the gradient at the logits and $J_X$ the Jacobian of the logits with respect to the parameters under the backward rule of computation $X$. Backpropagation \emph{pulls back} the output signal to the weights via $g_X=J_X^\top v_X$. Comparing the trainer $t$ with a specified reference $s$ gives
\begin{equation}
  g_t-g_s =
  \underbrace{J_t^\top(v_t-v_s)}_{\text{logit-gradient discrepancy}}
  + \underbrace{(J_t-J_s)^\top v_s}_{\text{Jacobian discrepancy}} .
  \label{eq:split}
\end{equation}
With actions, advantages and rollout probabilities fixed, matching the full distributions in Eq.~\eqref{eq:tis} eliminates the first term in Eq.~\eqref{eq:split}. The second can persist because the two Jacobians propagate the same output signal through different intermediate states. More generally, the two terms can reinforce or cancel each other, so the output discrepancy alone does not determine the gradient error.

\Needspace{8\baselineskip}
\subsection{Holding the Loss Fixed While Changing the Backward Pass}

At layer~$i$, activation straight-through estimation (A-STE) uses the decoded sampler state $\widehat h_i$ in the forward pass and sends the incoming derivative unchanged to the local output $h_i^{(t)}$ in the backward pass~\cite{bengio2013ste,samplerreplay2026}.
\begin{equation}
  \underbrace{\vphantom{\frac{\partial\ell}{\partial h_i^{(t)}}}\widetilde h_i=h_i^{(t)}+\sg\!\left(\widehat h_i-h_i^{(t)}\right)}_{\text{forward substitution}},
  \qquad
  \underbrace{\frac{\partial\ell}{\partial h_i^{(t)}}=\frac{\partial\ell}{\partial\widetilde h_i}}_{\text{backward transfer}} .
  \label{eq:aste}
\end{equation}
\begin{figure}[t]
\centering
\includegraphics[width=\linewidth]{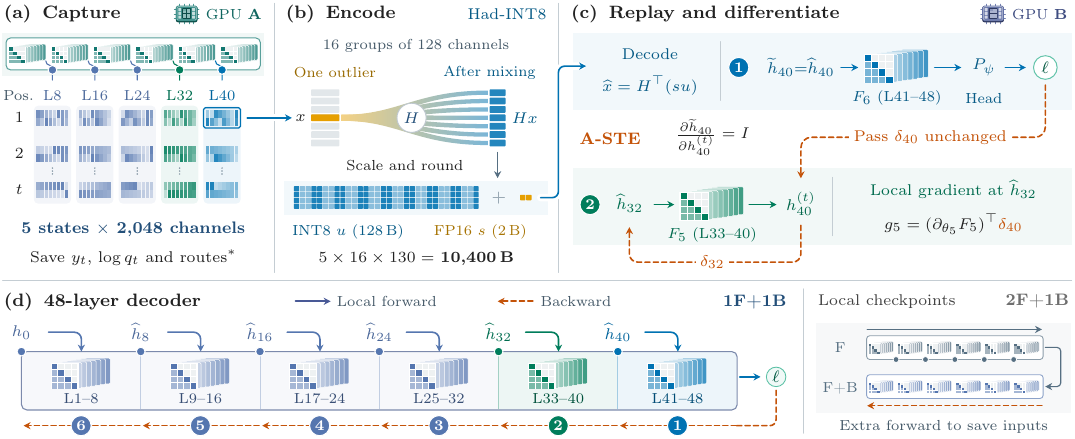}
\caption{\textbf{The same anchors supply the forward values and the checkpoints for backpropagation.} (a,b) Hadamard mixing spreads an isolated outlier over 128 channels. Five encoded states cost 10,400 bytes per position on Qwen3-30B-A3B. Packed expert indices ($^{*}$) add 384 bytes. (c) The trainer evaluates the loss from the layer-40 anchor (blue) and passes its derivative to the local output recomputed from layer~32 (green). (d) Numbers indicate backward-pass order (dashed).}
\label{fig:arch}
\end{figure}
\Needspace{5\baselineskip}
The BF16 controls copy the stored tensor directly to avoid roundoff in Eq.~\eqref{eq:aste}. Suppose layouts $U,V$ share a \emph{complete} last anchor $\widehat h_b$ that supplies every value the suffix reads across layer~$b$. With weights, tokens, masks, loss inputs, suffix routes and randomness fixed, a deterministic suffix $F_{b+1:L}$ including the head yields identical logits, loss and boundary derivative $\delta_b$ in both layouts:
\begin{equation}
 z_U=z_V=F_{b+1:L}(\widehat h_b),\quad
 \ell_U=\ell_V,\quad
 g_{U,\le b}-g_{V,\le b}
 =\bigl(J^{(b)}_U-J^{(b)}_V\bigr)^\top\delta_b ,
 \label{eq:boundary}
\end{equation}
where $J_X^{(b)}$ is the straight-through prefix Jacobian and $g_{X,\le b}$ the prefix contribution before summing tied weights. With stop-gradient offsets frozen, both local surrogate graphs pass through $(\theta,\widehat h_b)$. Their tangents $(u,J_X^{(b)}u)$ along a weight perturbation $u$ can differ. Only the component along $\delta_b$ affects the directional loss derivative (Figure~\ref{fig:pullback}). Equal losses alone do not fix $\delta_b$; when suffix passes differ, we share it explicitly (Appendix~\ref{sec:trajectory}).

\subsection{Gradient Error Under Optimal Rescaling}
\label{sec:geometry}

For nonzero gradients $g_X$ and $g_s$, let $\theta_X$ denote the angle between them and $E_X=\|g_X-g_s\|_2/\|g_s\|_2$ the relative error. Projecting $g_s$ onto the line spanned by $g_X$ gives the optimal scale and the residual error:
\begin{equation}
  c^*=\frac{\langle g_X,g_s\rangle}{\|g_X\|_2^2},\qquad
  \min_{c\in\mathbb R}\frac{\|c\,g_X-g_s\|_2}{\|g_s\|_2}
  =\sqrt{1-\frac{\langle g_X,g_s\rangle^2}{\|g_X\|_2^2\|g_s\|_2^2}}
  =\sin\theta_X .
  \label{eq:sinbound}
\end{equation}
For $E_X>0$, $\sin\theta_X/E_X$ is the fraction of error remaining after optimal rescaling. Equation~\eqref{eq:sinbound} applies to a single scalar per batch, not to token-dependent weights that can also change the gradient direction.

\section{Sparse Activation Replay}
\label{sec:method}

\subsection{Choosing the State and the Layer}

\begin{figure}[t]
\centering
\includegraphics[width=\linewidth]{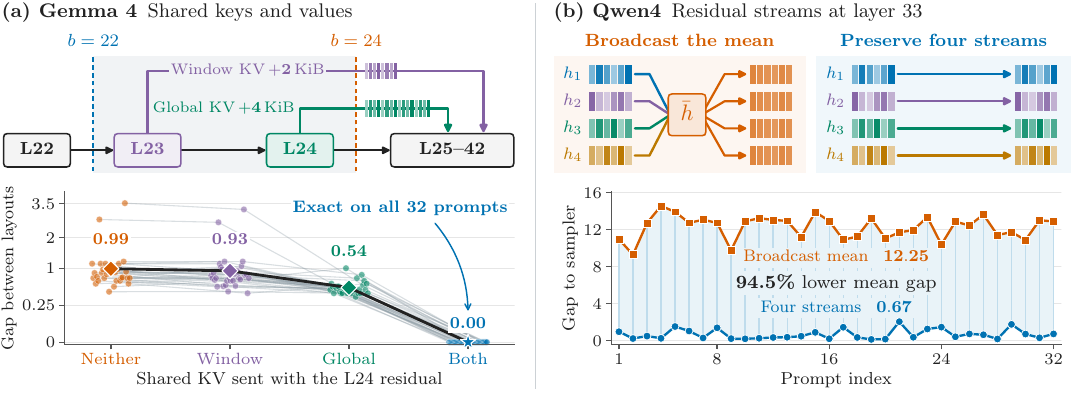}
\caption{\textbf{Which states must cross a replay boundary?} Each panel measures the maximum absolute logit gap at the last position on 32 prompts. (a) At layer~24, Gemma~4 requires both caches for exact agreement across layouts. Gray lines follow prompts and black connects means on a square-root scale. (b) Both Qwen4 encodings give identical logits across layouts, yet retaining all four streams brings logits closer to the sampler on every prompt.}
\label{fig:models}
\end{figure}

The sampler records anchors during prefill and decoding. To determine what to store at each boundary, we trace every input the suffix reads across it (Figure~\ref{fig:models}). In Gemma~4, moving the boundary from layer~22 to 24 requires two additional shared key--value (KV) caches at 6\,KiB per token. In Qwen4, broadcasting the mean residual suffices for identical logits across layouts, but retaining all four streams reduces the mean logit discrepancy from the sampler by 94.5\% (Appendix~\ref{sec:architectures}).

For a fixed terminal layer $b$ in an $L$-layer decoder, let $F_j$ span layers $b_{j-1}+1$ through $b_j$, where
\[
  0=b_0<b_1<\cdots<b_C=b\le b_{C+1}=L .
\]
If $b=L$, the last block is the identity. Even spacing minimizes the maximum block length:
\[
  \min_{b_1,\ldots,b_{C-1}}\;\max_{1\le j\le C+1}(b_j-b_{j-1})
    =\max\{\lceil b/C\rceil,L-b\} .
\]
With exact resets, unit gain and uniform bounds on local error and sensitivity, a block of length $d$ contributes at most a constant times $d(d-1)/2$ to gradient error. Balancing the prefix block lengths minimizes the sum of these bounds, not necessarily the observed error (Appendix~\ref{app:math}).

To keep an outlier from dominating the scale of a group of 128 channels, Had-INT8 mixes each group $x$ with an orthogonal Walsh--Hadamard transform $H$ before quantization~\cite{ashkboos2024quarot}. Given a scale floor $\epsilon>0$, we compute the scale $s$, the integer codes $u$ and the decoded state $\widehat x$ as follows:
\[
  s=\max\!\left\{\|Hx\|_\infty/127,\epsilon\right\},\qquad
  u=\operatorname{clip}(\operatorname{round}(Hx/s),-127,127),\qquad
  \widehat x=H^\top(su).
\]
Each group takes 130 bytes for 128 codes and an FP16 scale, so five anchors cost less to send than three raw BF16 states. Sending expert indices separately keeps routing decisions fixed as we vary the activation budget.

\subsection{Single-Forward Backpropagation from Anchors}
\label{sec:reuse}

Complete anchors also serve as checkpoints. In Figure~\ref{fig:arch}, the trainer can compute the loss from the layer-40 anchor before evaluating the first 40 layers. Evaluating each block just before differentiating it requires one forward and one backward pass (\texttt{1F+1B}), rather than the \texttt{2F+1B} of full activation recomputation. In Algorithm~\ref{alg:1f1b}, $E_\phi$ embeds the tokens, $P_\psi$ includes the final normalization and head, and $\ell_{\mathcal B}$ aggregates Eq.~\eqref{eq:tis} for TIS. For output $v$ and incoming derivative $d$, we use the vector--Jacobian product
\[
  \operatorname{VJP}_w(v,d)=\left(\frac{\partial v}{\partial w}\right)^\top d .
\]

\begin{algorithm}[htbp]
\caption{Sparse activation replay with single-forward block backpropagation (\texttt{1F+1B})}
\label{alg:1f1b}
\footnotesize
\begin{algorithmic}[1]
\REQUIRE Batch $\mathcal B$, cuts $0=b_0<\cdots<b_C\le b_{C+1}=L$, complete encoded anchors $a_1,\ldots,a_C$ with $C\ge 1$
\STATE $x\gets\operatorname{Decode}(a_C)$ \replaynote{Terminal anchor fixes the suffix input.}
\STATE $\mathcal L\gets\ell_{\mathcal B}\!\left(P_\psi(F_{C+1}(x;\theta_{C+1}))\right)$ \replaynote{Evaluate loss on the shared suffix.}
\STATE $(\delta_{b_C},g_{C+1},g_\psi)\gets\operatorname{VJP}_{(x,\theta_{C+1},\psi)}(\mathcal L,1)$ \replaynote{Backpropagate suffix derivative to $b_C$.}
\FOR{$j=C,C-1,\ldots,1$}
  \STATE $x\gets E_\phi(x_{\rm in})$ \textbf{if} $j=1$ \textbf{else} $\operatorname{Decode}(a_{j-1})$ \replaynote{Load left boundary of block $j$.}
  \STATE $v\gets F_j(x;\theta_j)$ \replaynote{Forward pass retaining only local activations.}
  \STATE $(\delta_{b_{j-1}},g_j)\gets\operatorname{VJP}_{(x,\theta_j)}(v,\delta_{b_j})$ \replaynote{STE routes $\delta_{b_j}$ unchanged into $v$.}
  \STATE Release internal activations of $F_j$. \replaynote{Retain $\delta_{b_{j-1}}$ for the preceding block.}
\ENDFOR
\STATE $g_\phi\gets\operatorname{VJP}_\phi(x,\delta_0)$ \replaynote{Propagate boundary derivative into embedding.}
\RETURN $\mathcal L$ and $(g_\phi,g_1,\ldots,g_{C+1},g_\psi)$ \replaynote{Sum contributions for tied weights.}
\end{algorithmic}
\end{algorithm}

With identical decoded inputs and deterministic block operations, reverse induction gives the same gradients as injecting the same anchors in an ordinary forward pass. This optional schedule requires enough memory for the internal activations of the largest block.

\FloatBarrier
\section{Gradient Fidelity on Fixed Trajectories}
\label{sec:diagnostic}

\subsection{Replay with Signed Policy Gradients}
\label{sec:policycheck}

To isolate the effect of omitting intermediate states, we compare sparse and dense replay under the same backward rule. Qwen3-30B-A3B-Base generated four responses per DAPO question on B200 with a 2,048-token cap. Each response's advantage is its binary reward minus the mean reward of the other three~\cite{ahmadian2024rloo}. We combine the four gradients before measuring error because signed contributions can cancel. Identical rewards on 29 of 63 questions made all advantages zero and relative error undefined. For the remaining 34, we differentiate Eq.~\eqref{eq:tis} on H200 and measure relative $\ell_2$ error over all parameters against dense replay through layer~40 on that GPU.

Both layouts used 20\,KiB per position and shared the BF16 state at layer~40. As Eq.~\eqref{eq:boundary} predicts, sampled log probabilities, loss and output-head gradients matched bit for bit. Spacing the four earlier anchors reduced mean error from 10.78\% to 1.79\% (Figure~\ref{fig:showcase}b), a paired reduction of 8.99 percentage points (95\% bootstrap CI 4.89 to 13.98). The reduction held on all 34 questions even when restricted to prefix expert weights (Table~\ref{tab:policy}). With five Had-INT8 anchors, spacing also reduced mean error in BF16 weight increments after AdamW from 18.16\% to 9.26\% across three H200 runs. In a separate test after twenty updates, the accuracy difference between spacing and clustering was $+0.29$ points (95\% CI $-1.50$ to $+2.08$; Appendix~\ref{app:learning}).

\subsection{Anchor Placement Across Seven Decoders}
\label{sec:cross}

We transfer BF16 states in both directions between B200 and H100 for seven decoders~\cite{yang2025qwen3,qwen35moe,nemotron3nano2025,gemma4e4b2026,qwen4moe2026}. For each of 128 math and 128 coding prompts, $g_s$ concatenates full-attention query gradients through layer~$b$ from a parallel pass on the source GPU. The receiver replays expert indices and recomputes routing weights locally ($R$), using native execution on dense models. Adding a terminal state at $b$ and four spaced ($B$) or clustered ($C$) states yields identical logits, loss and boundary derivatives \emph{between the two layouts}. Four Qwen3 and Qwen3.5 models also have terminal-only and dense controls (Appendix~\ref{app:cross}).

\begin{table}[!htbp]
\centering
\datatablesetup
\setlength{\tabcolsep}{2pt}
\renewcommand{\arraystretch}{1.18}
\newcommand{\budgetgain}[3]{%
  \begingroup\setlength{\fboxsep}{0pt}%
  \colorbox{replayblue!#1}{\makebox[\linewidth]{\rule[-3pt]{0pt}{12pt}%
    \tbkey{#2}\hspace{1pt}{\scriptsize\mdseries\color{tablenote}$\pm$#3}}}\endgroup}
\begin{tabularx}{\linewidth}{L N{24pt} N{39pt} N{41pt} *{4}{N{46pt}} *{3}{N{23pt}}}
\toprule
\multicolumn{2}{l}{\raisebox{-8pt}[0pt][0pt]{\tbkey{Decoder}}} &
\multicolumn{2}{c}{\tbkey{Five BF16 states}} &
\multicolumn{4}{c}{\tbkey{Mean error reduction}\enspace $R \to B$ (\%)} &
\multicolumn{3}{c}{\tbkey{Prompt pairs}}\\
\cmidrule(lr){5-8}
\multicolumn{2}{c}{} &
\scriptsize Payload & \scriptsize Max.\ gap &
\multicolumn{2}{c}{B200 $\to$ H100} & \multicolumn{2}{c}{H100 $\to$ B200} &
\multicolumn{3}{c}{$B$ vs.\ $C$}\\
\cmidrule(lr){1-2}\cmidrule(lr){3-4}\cmidrule(lr){5-6}\cmidrule(lr){7-8}\cmidrule(lr){9-11}
Model & $b/L$ & \scriptsize KiB/token & $C \to B$ &
Math & Code & Math & Code & Win & Tie & Loss\\
\midrule
Nemotron~3~Nano & 43/52 & 26.25 & $39\to 9$ & \budgetgain{21}{47.5}{2.9} & \budgetgain{19}{42.2}{4.6} & \budgetgain{23}{51.4}{2.6} & \budgetgain{20}{45.5}{4.2} & 424 & 4 & 84 \\
Gemma~4~E4B-it & 22/42 & 25.00 & $18\to 5$ & \budgetgain{38}{86.2}{2.2} & \budgetgain{28}{62.9}{12.4} & \budgetgain{39}{88.7}{4.0} & \budgetgain{20}{45.1}{6.8} & 263 & 235 & 14 \\
Qwen4-35B-A3B & 33/40 & 80.00 & $29\to 7$ & \budgetgain{22}{50.4}{2.8} & \budgetgain{30}{67.5}{2.6} & \budgetgain{22}{49.8}{2.9} & \budgetgain{31}{70.8}{3.6} & 491 & 14 & 7 \\
\tbsep
Qwen3.5-9B & 27/32 & 40.00 & $23\to 6$ & \budgetgain{26}{58.5}{3.2} & \budgetgain{33}{74.3}{3.4} & \budgetgain{22}{50.5}{4.2} & \budgetgain{37}{84.8}{4.5} & 472 & 36 & 4 \\
Qwen3.5-35B-A3B & 33/40 & 20.00 & $29\to 7$ & \budgetgain{18}{41.9}{5.4} & \budgetgain{30}{68.1}{5.4} & \budgetgain{20}{46.2}{6.3} & \budgetgain{33}{74.3}{5.2} & 307 & 190 & 15 \\
Qwen3-8B & 30/36 & 40.00 & $26\to 6$ & \budgetgain{21}{46.8}{3.9} & \budgetgain{14}{32.1}{10.9} & \budgetgain{21}{46.6}{4.1} & \budgetgain{22}{51.1}{12.9} & 233 & 276 & 3 \\
Qwen3-30B-A3B & 40/48 & 20.00 & $36\to 8$ & \budgetgain{26}{59.6}{3.6} & \budgetgain{17}{39.7}{6.0} & \budgetgain{25}{56.7}{4.7} & \budgetgain{13}{30.2}{6.9} & 174 & 330 & 8 \\
\bottomrule
\end{tabularx}
\tbnote{$b/L$ gives the terminal layer and depth. Gaps count layers between anchors, starting at the input.
Payload excludes routes. Darker cells mark larger reductions from route replay ($R$, native on dense models)
to spaced anchors ($B$). Entries show the estimate and one paired bootstrap SE over 128 prompts.
Counts compare $B$ with clustered anchors ($C$) on 256 prompts in each direction.}
\caption{\textbf{Five BF16 states reduce mean query gradient error by 30.2--88.7\% relative to $R$.}
At the same cost, spacing beats clustering on average in every model, task and transfer direction.}
\label{tab:budget}
\end{table}

\begin{figure}[tbp]
\centering
\includegraphics[width=\linewidth]{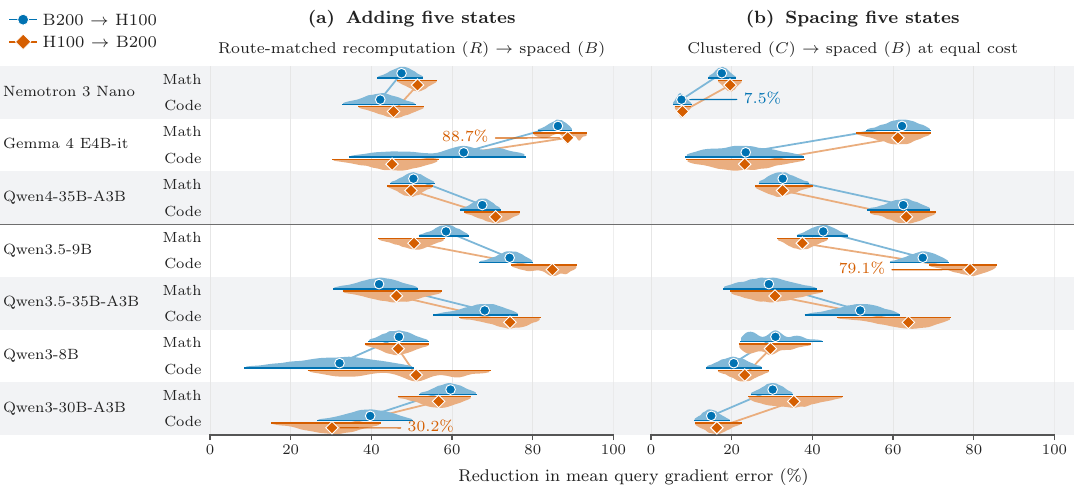}
\caption{\textbf{Spacing reduces mean query-gradient error by 7.5--79.1\% at fixed cost.} (a) Five evenly spaced BF16 states augment route-matched recomputation ($R$). (b) Moving four clustered states earlier keeps the terminal state and loss fixed. Markers show relative reductions in mean error over 128 prompts per task. Lines link tasks within a transfer direction. Shading shows the central 95\% of paired bootstrap draws at equal peak height.}
\label{fig:cross}
\end{figure}

At equal activation payload, spacing reduced mean error in all 28 comparisons (Figure~\ref{fig:cross}b, Table~\ref{tab:budget}). A layerwise analysis on Qwen3 illustrates how anchor placement affects the prefix Jacobian even with a common boundary derivative. Clustering restored the inputs to the last four prefix layers exactly, but larger errors in earlier layers outweighed this local advantage on all 32 prompts (Appendix~\ref{sec:probe}).

\begin{figure}[t]
\centering
\includegraphics[width=\linewidth]{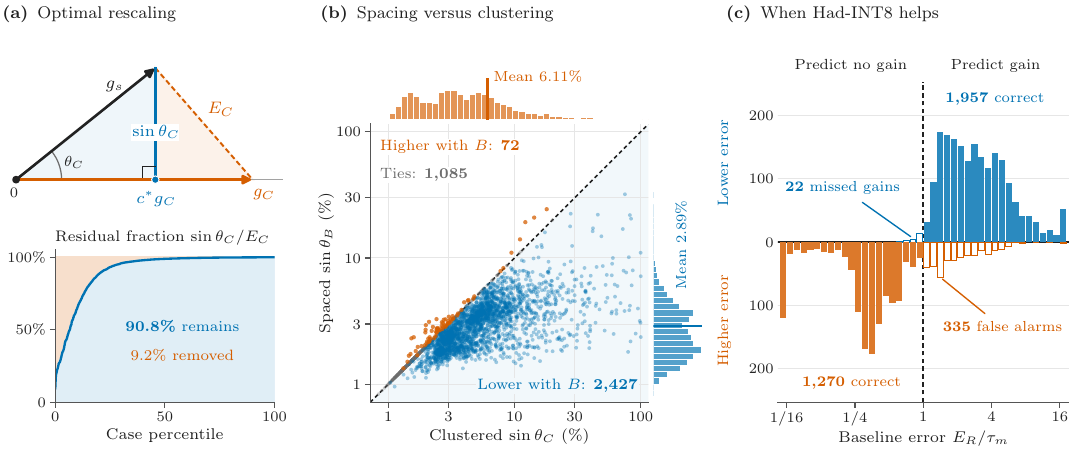}
\caption{\textbf{Spacing lowers mean error after optimal rescaling.}
(a) For $\|g_s\|_2=1$, the perpendicular gives the residual. The areas show the mean fractions retained
and removed for $E_C>0$. (b) Points below the diagonal favor spacing. Counts and means include 44 ties
at zero omitted from the log axes. (c) Bars count decreases and increases in error with Had-INT8 relative
to route replay. Open bars mark cross-direction prediction errors. End bins include the tails.}
\label{fig:geometry}
\end{figure}

\noindent\textbf{Direction of the error.}
Of 1,024 native Qwen3 and Qwen3.5 pairs, 277 had identical final-position logits and 262 of those had different query gradients. Across the seven decoders, even the best scalar correction per example leaves an average of \textbf{90.8\%} of the original clustered error ($\sin\theta_C/E_C$ on 3,540 nonzero cases, Figure~\ref{fig:geometry}a). Spacing reduces mean $\sin\theta$ from 0.0611 to 0.0289 across all 3,584 cases (Figure~\ref{fig:geometry}b).

\Needspace{7\baselineskip}
\noindent\textbf{Effect of compression.}
Relative to $R$, five spaced BF16 anchors reduced mean error in all 28 comparisons, whereas Had-INT8 anchors ($B_8$) did so in 18. Let $e=(g_B-g_s)/\|g_s\|$ denote the normalized error before compression and $d=(g_{B_8}-g_B)/\|g_s\|$ the perturbation due to compression. The change in squared error is
\[
  E_{B_8}^2-E_B^2 = 2\langle e,d\rangle+\|d\|^2 .
\]
This change can have either sign, depending on the alignment of $e$ and $d$. We estimate a typical compression penalty for model $m$ from the positive part of this change:
\[
  \tau_m=\operatorname{median}\sqrt{\max(0,E_{B_8}^2-E_B^2)} .
\]
Predicting $E_{B_8}<E_R$ when $E_R>\tau_m$ yields 90.0\% accuracy with calibration in the opposite GPU direction on the same prompts and 89.5\% with calibration on the other task using disjoint prompts. In the former setting, Had-INT8 reduced error in 0 of 983 cases below $0.5\tau_m$ and 420 of 438 at or above $5\tau_m$ (Figure~\ref{fig:geometry}c). This diagnostic requires reference gradients and reuses 256 prompts across models and directions.

\Needspace{6\baselineskip}

\subsection{Gradient Fidelity to the Cached Sampler}
\label{sec:cachecheck}

\begin{figure}[t]
\centering
\includegraphics[width=\linewidth]{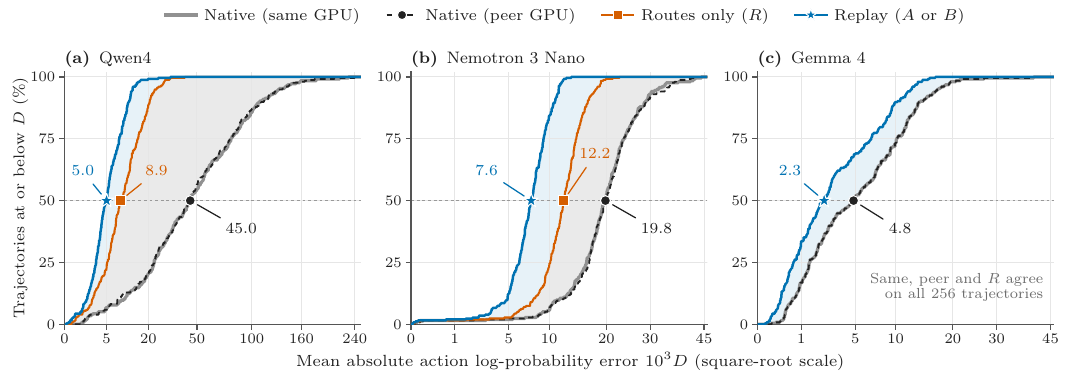}\par
\vspace{3pt}
\includegraphics[width=\linewidth]{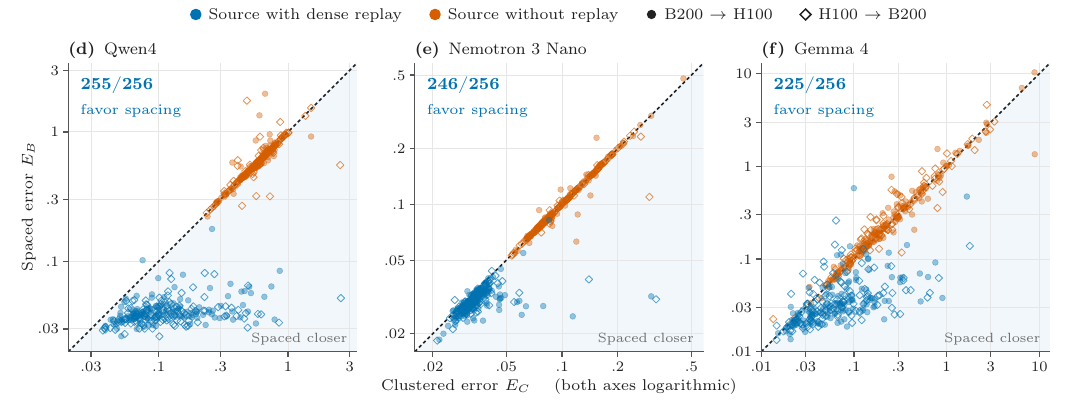}
\caption{\textbf{Identical scores can mask different gradient errors.}
(a--c) Curves show the distribution of mean absolute log-probability error $D$ over 256 trajectories per model. Markers give medians. Scores coincide for $A$ and $B$.
(d--f) Points below the diagonal favor spacing. Counts use dense replay on the source GPU (blue).}
\label{fig:trajectory}
\end{figure}

The reference computation matters when evaluating gradient fidelity. With actions fixed across 768 autoregressive rollouts, a terminal anchor alone reproduced all 393,216 action log probabilities of dense replay on the receiving GPU. Adding four interior anchors brought query gradients closer to those of dense replay on the generating GPU for 766 trajectories (Appendix~\ref{sec:trajectory}). Yet the advantage of spacing over clustering nearly vanished when we replaced dense replay with ordinary recomputation as the reference (Figure~\ref{fig:trajectory}).

Because both references process tokens in parallel, we also differentiated the sampler's own computation through prefill and every cache update, holding the actions fixed. At the 512-action cap, spacing reduced query-gradient error relative to clustering on 709 of 768 trajectories, with one tie. All six mean reductions across Qwen4, Nemotron~3 Nano and Gemma~4 remained significant after correction for multiple comparisons. With chat templates, a 2K cap and a fixed terminal derivative, spacing again reduced mean query-gradient error relative to clustering in all six transfers (Table~\ref{tab:cachedref}, Appendix~\ref{app:cachedchecks}).

\begin{figure}[t]
\centering
\includegraphics[width=\linewidth]{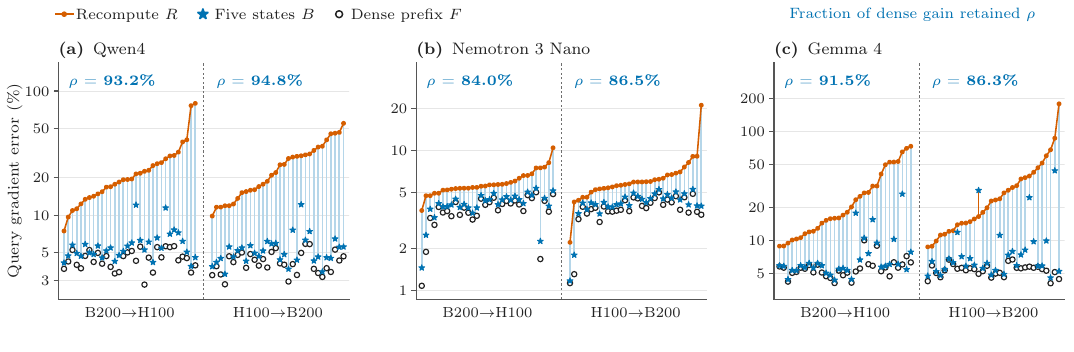}
\caption{\textbf{Five anchors recover most of the gradient improvement from dense replay.} Lines pair route replay ($R$) with five spaced anchors ($B$) by rollout, sorted by $R$ error. Circles mark dense replay ($F$). For each transfer we average relative errors against the cached gradient over 32 prompts including pilots, then compute $\rho=(\bar E_R-\bar E_B)/(\bar E_R-\bar E_F)$.}
\label{fig:recovery}
\end{figure}

Across six transfers with a 2K generation cap, five spaced anchors recovered \textbf{84.0--94.8\%} of the reduction in mean query-gradient error that dense replay achieved over route replay (Figure~\ref{fig:recovery}). They often brought the receiver closer to the cached gradient than recomputing on the sampling GPU itself. On 189 of 192 trajectories, both measurements of $B$ on the receiver had lower error than all four measurements of $R$ across the two GPUs in a post hoc comparison. On Qwen4, spacing lowered reward-weighted query-gradient error on all seven mixed-reward questions from B200 and all five from H100 (Table~\ref{tab:signed}). Only the B200 sample met our prespecified minimum of six mixed-reward questions.

Two trainers can agree with each other while both differ from the sampler. Let $x$ and $y$ denote the query gradients from the two parallel passes and $c$ the cached sampler gradient. On each trajectory,
\[
  \frac{\|x-c\|_2^2+\|y-c\|_2^2}{2}
  =\underbrace{\left\|\tfrac12(x+y)-c\right\|_2^2}_{\text{squared midpoint error}}
   +\underbrace{\tfrac14\|x-y\|_2^2}_{\text{squared half-distance}}.
\]
We divide each term by $\|c\|_2^2$ before averaging over trajectories and taking square roots. On 32 Gemma~4 rollouts generated on B200, switching from $R$ to $B$ barely changed the RMS half-distance between trainers (0.62\% to 0.65\%) but reduced the RMS error of their midpoint from 33.1\% to 8.8\%.

\Needspace{6\baselineskip}
Figure~\ref{fig:trajectory}d--f compares query gradients against a reference on the sampling GPU. Table~\ref{tab:cachedref} also reports distances between trainers across all text parameters, normalized by the source gradient norm under $R$ on each trajectory. On routed weights, $B$ reduced this distance relative to $R$ on all 56 Qwen4 and 54 of 56 Nemotron~3 trajectories, with lower means in every expert layer on long responses (Appendix~\ref{app:cachedchecks}).

\begin{table}[!htbp]
\centering
\datatablesetup
\setlength{\tabcolsep}{3pt}
\renewcommand{\arraystretch}{1.16}
\begin{tabularx}{\linewidth}{L N{38pt} N{38pt} N{68pt} !{\hspace{4pt}} N{38pt} N{38pt} N{68pt} N{56pt}}
\toprule
& \multicolumn{3}{c}{\tbkey{Query gradient error}\enspace ($n=24$)}
& \multicolumn{3}{c}{\tbkey{Full gradient distance}\enspace ($n=28$)}
& \tbkey{Experts}\\
\cmidrule(lr){2-4}\cmidrule(lr){5-7}\cmidrule(lr){8-8}
Model & $C_{\rm fix}$ (\%) & $B$ (\%) & $C_{\rm fix}-B$ (pp)
& $R$ (\%) & $B$ (\%) & $R-B$ (pp) & Wins for $B$\\
\midrule
\tbgroup{8}{B200 $\to$ H100}
Qwen4 & 19.08 & 6.01 & \tbpositive{13.08}{1.85} & 32.00 & 4.28 & \tbpositive{27.72}{3.67} & 28/28 \\
Nemotron~3 & 4.83 & 4.25 & \tbpositive{0.59}{0.09} & 4.23 & 2.45 & \tbpositive{1.79}{0.21} & 27/28 \\
Gemma~4 & 14.43 & 7.71 & \tbpositive{6.73}{2.98} & 1.05 & 0.94 & \tbpair{0.11}{0.08} & \tbref{---} \\
\tbgroup{8}{H100 $\to$ B200}
Qwen4 & 18.93 & 5.06 & \tbpositive{13.87}{1.66} & 32.15 & 4.14 & \tbpositive{28.01}{3.20} & 28/28 \\
Nemotron~3 & 5.66 & 4.22 & \tbpositive{1.44}{0.64} & 3.93 & 2.34 & \tbpositive{1.59}{0.20} & 27/28 \\
Gemma~4 & 19.71 & 10.03 & \tbpositive{9.68}{3.99} & 0.96 & 1.05 & \tbpair{-0.09}{0.09} & \tbref{---} \\
\bottomrule
\end{tabularx}
\tbnote{Both analyses use a 2K generation cap and equal numbers of math and code prompts. The 24 query cases per row are a subset of the 28 full-gradient cases.
Query errors use the source GPU's cached backward pass as reference. The clustered layout $C_{\rm fix}$ shares the terminal derivative of $B$.
Cross-GPU distances are normalized by the source $R$ norm. Expert wins count prompts with lower distance on routed weights.
Differences in percentage points (pp) include one paired bootstrap SE. Blue marks significant reductions after Bonferroni correction.}
\caption{\textbf{Spacing five anchors reduces query gradient error in all six transfers.}
Both MoE models also show closer agreement across GPUs on full gradients than with route replay alone.}
\label{tab:cachedref}
\end{table}

\FloatBarrier
\Needspace{10\baselineskip}
\section{Online Learning with Low-Precision Rollouts}
\label{sec:online}

\subsection{Training Protocol and 100-Step Evaluation}
\label{sec:int3online}

We train Qwen3-30B-A3B-Base on DAPO-Math-17k~\cite{dapomath} using BF16, TIS and R3, sampling eight responses to each of 16 questions per update. We measure token-level discrepancy by averaging $k_3=\exp(\Delta)-1-\Delta$, where $\Delta=\log p_\theta(y)-\log q(y)$. In addition to raw accuracy, we report \emph{screened accuracy}, which assigns zero credit to short, answer-only or repetitive responses without excluding any questions (Appendix~\ref{app:int3audit}).

With INT3 sampling on H200 and BF16 training on B200 (Figure~\ref{fig:showcase}a), the runs without replay reached the 4,096-token cap on 498 of 512 validation responses at step~100 and produced no parseable answers. Five anchors yielded 67 correct responses, a gain of \textbf{13.09 percentage points}. Screening retained all 55 correct responses on shuffle~42 but none of the 12 on shuffle~123, where the median response length was six tokens. The screened gain of 10.74 points thus came entirely from shuffle~42. Differences in prefix caching and changes to packing after restarts limit what we can attribute to replay.

\subsection{Replay and Anchor Placement Under Matched Training Conditions}
\label{sec:closedloop}

We disabled prefix caching and matched hardware, packing and training questions across methods within each of three INT3 shuffles. At step~60, replacing top-128 score centering (SC128) with five Had-INT8 anchors raised mean screened DAPO-val240 accuracy from 6.11\% to 16.81\% with anchors every eight layers through layer~40 ($B$) and to 20.83\% with anchors at layers~36--40 ($C$). To distinguish replay from the removal of SC128, we then ran three controls with TIS and R3 alone ($N$). Relative to $N$ (8.33\%), mean gains were \textbf{8.47 points} for $B$ and \textbf{12.50 points} for $C$ (Table~\ref{tab:closedloop}), although $N$ exceeded $C$ by seven correct answers on shuffle~123.

\begin{figure}[t]
\centering
\includegraphics[width=\linewidth]{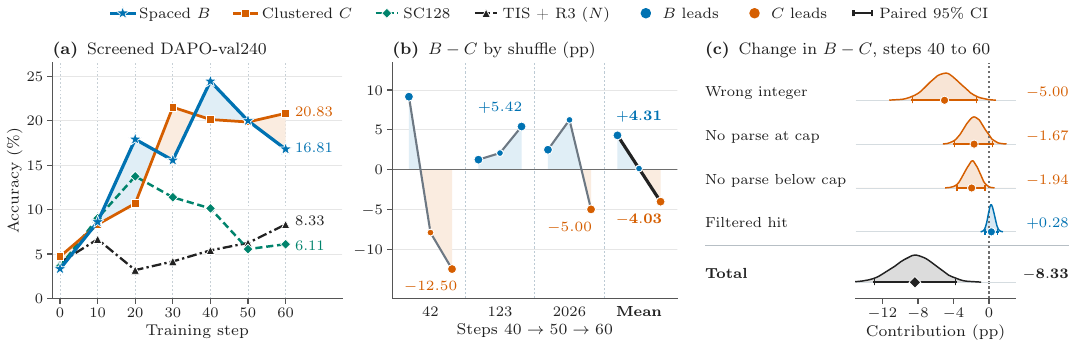}
\caption{\textbf{The relative accuracy of spaced and clustered anchors reverses between steps 40 and 60.}
(a) Mean screened accuracy across three shuffles. (b) Each line connects steps 40, 50 and 60. (c) For each question solved by only one layout, we assign $+1$ ($B$ only) or $-1$ ($C$ only) to the other response's error category. Changes use all 720 question--shuffle pairs. Curves show smoothed bootstrap distributions and bars give paired 95\% intervals over questions.}
\label{fig:closedloop}
\end{figure}

\Needspace{5\baselineskip}
Contrary to our prediction based on fixed-trajectory gradients, \textbf{mean screened DAPO-val240 accuracy was 4.03 percentage points higher with clustering} than with spacing at the prespecified step~60 (paired 95\% CI 0.69 to 7.50, Holm-adjusted $p=0.019$). The interval reflects variation across questions conditional on the three training histories. Mean AIME24 accuracy was identical. In a retrospective comparison, the $B-C$ difference shifted from $+31$ correct answers at step~40 to $-29$ at step~60 ($-8.33$ points, 95\% CI $-12.92$ to $-3.75$; Figure~\ref{fig:closedloop}). Over this interval, $B$ lost 101 of its 176 correct answers and gained 46, whereas $C$ lost 60 of 145 and gained 65. Shuffle~42 accounted for 52 of the 60 net answers. Across the other two shuffles combined, $B$ led $C$ by nine correct answers at step~40 and by one at step~60.

\Needspace{6\baselineskip}
Incorrect integers accounted for 36 of the 60 net answers, compared with 12 for responses that reached the token cap without a parseable integer (Figure~\ref{fig:closedloop}c). On shuffle~42, $B$ reached the cap without a parseable answer on 28 of the 40 questions solved only by $C$ at step~60. On shuffle~2026, none of the 29 corresponding failures reached the cap. In that shuffle, the layouts differed by twelve correct answers despite similar numbers of mixed-reward training groups in updates 51--60 (77 of 160 for $B$, 79 for $C$). With one sample per question, these counts cannot establish forgetting or predict the effect of a longer response budget.

\subsection{Token Discrepancy and Subsequent Accuracy}
\label{sec:outputonline}

Across five ten-step windows per shuffle, the layout with lower mean training $k_3$ had higher screened accuracy ten steps later in seven cases and lower accuracy in seven, with one tie. On shuffle~123, for instance, $C$ had lower $k_3$ over steps 41--50 (0.031 versus 0.063), yet $B$ had higher accuracy at step~60. These comparisons are descriptive because windows from the same run share a training history.

In a separate 50-step study, five anchors increased the number of correct DAPO answers from 1 to 64 out of 256, compared with 3 to 25 in a repeat with the same shuffle (Table~\ref{tab:online50}). With replay, mean response length over the final ten training batches fell from 806 tokens to seven in the repeat. The validation texts were unavailable, so we could not apply the same screening criteria to these results.

\begin{table}[!htbp]
\centering
\datatablesetup
\setlength{\tabcolsep}{2.5pt}
\renewcommand{\arraystretch}{1.13}
\begin{tabularx}{\linewidth}{L N{50pt} N{16pt} N{22pt} N{45pt} N{39pt} *{4}{N{34pt}} N{42pt}}
\toprule
\multicolumn{2}{c}{\tbkey{Training recipe}} &
\multicolumn{3}{c}{\tbkey{Activations}} &
\tbkey{Median} &
\multicolumn{4}{c}{\tbkey{Validation accuracy (\%)} by step} &
\tbkey{Change}\\
\cmidrule(lr){1-2}\cmidrule(lr){3-5}\cmidrule(lr){6-6}\cmidrule(lr){7-10}\cmidrule(lr){11-11}
Method & Corr. & $C$ & Last & KiB/token & $10^3 k_3$ & 0 & 20 & 40 & 50 & $\Delta$ (pp) \\
\midrule
\tbgroup{11}{Synchronous \quad H200 NVL (INT3) $\to$ B200 (BF16) \quad 4,096-token response limit}
Routes only & TIS & 0 & \tbref{---} & 0 & \tbnum{000.00}{140.18} & 6.25 & 7.42 & 12.11 & 0.39 & \tbnum{$+00.00$}{$-7.03$} \\
Routes only & TIS + SC & 0 & \tbref{---} & 0 & \tbnum{000.00}{247.98} & 5.47 & 5.86 & 7.81 & 1.56 & \tbnum{$+00.00$}{$-4.30$} \\
\tbsep
\method & TIS & 5 & 40 & 10.156 & \tbnum{000.00}{69.28} & 1.95 & 22.27 & 22.66 & 25.00 & \tbnum{$+00.00$}{$+2.73$} \\
\tbfocus\tbkey{\method} & TIS & 6 & 48 & 12.188 & \tbnum{000.00}{0.18} & 4.30 & 19.53 & 26.95 & \textcolor{replayblue}{\tbkey{26.95}} & \tbnum{$+00.00$}{$+7.42$} \\
\tbgroup{11}{Synchronous repeat \quad H200 SXM (INT3) $\to$ B200 (BF16) \quad 4,096-token response limit}
Routes only & TIS & 0 & \tbref{---} & 0 & \tbnum{000.00}{466.42} & 3.12 & 7.03 & 1.17 & 1.17 & \tbnum{$+00.00$}{$-5.86$} \\
\tbfocus\tbkey{\method} & TIS & 5 & 40 & 10.156 & \tbnum{000.00}{104.66} & 4.30 & 3.12 & 5.08 & \textcolor{replayblue}{\tbkey{9.77}} & \tbnum{$+00.00$}{$+6.64$} \\
\bottomrule
\end{tabularx}
\tbnote{All runs use R3. SC denotes top-128 score centering. $C$ counts Had-INT8 anchors. Payload includes codes and scales. We report median $k_3$ over steps 1--50 and accuracy change from step~20 to~50. Blue marks the best final score per group.}
\caption{\textbf{DAPO accuracy at 50 steps.} We sample one answer per question on 256 problems with Qwen3-30B-A3B-Base (seed~42). The last group repeats the two INT3 runs with TIS and R3, with and without five anchors.}
\label{tab:online50}
\end{table}

\Needspace{11\baselineskip}
\subsection{Gradient Signals and Accuracy Over Longer Training Runs}
\label{sec:longrun}

\begin{figure}[t]
\centering
\includegraphics[width=\linewidth]{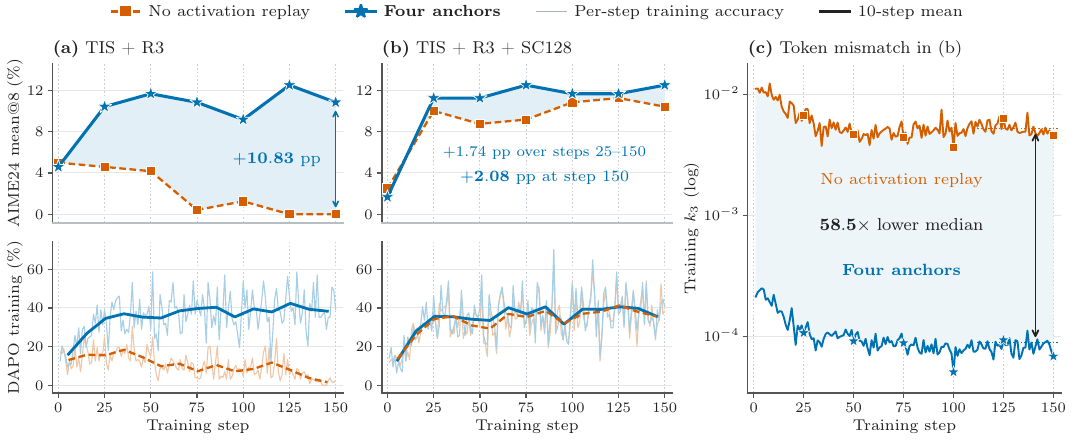}
\caption{\textbf{Four anchors retain a validation advantage through step~150 with either baseline.}
(a,b) AIME24 mean@8 every 25 steps (top) and DAPO training accuracy with disjoint ten-step means (bottom). (c) Only the runs in (b) logged $k_3$. The arrow compares medians. All runs use seed~42.}
\label{fig:longrun}
\end{figure}

In a 150-step study on eight B200 GPUs, sampling used MXFP4 experts and FP8 attention. At step~150, adding four anchors raised the number of correct AIME24 responses out of 240 from 0 to 26 without score centering (SC) and from 25 to 30 with SC (Figure~\ref{fig:longrun}). Replay improved accuracy at all six evaluations after initialization in both comparisons, each with a single training seed. With SC, median token discrepancy differed by a factor of 58.5, yet reward rates over the last 30 steps were similar (38.28\% without replay and 38.67\% with replay).

Neither sustained gradient signals nor exact token agreement guaranteed sustained accuracy in two further studies. With INT3 rounding, five anchors preserved nonzero policy gradients in 47 of the last 50 batches, compared with none without replay, even as validation accuracy declined from its peak (Figure~\ref{fig:independent}). On Countdown, two bitwise configurations maintained $k_3=0$ and a normalized effective sample size of one for 120 steps, yet accuracy fell 14.8 and 34.4 points from peak (Figure~\ref{fig:bitwise}, Table~\ref{tab:bitwise_qat}). Differences in training settings and response limits preclude attributing these declines to bitwise execution.

\section{Communication and Recomputation Costs}
\label{sec:ledger}

\begin{figure}[t]
\centering
\includegraphics[width=\linewidth]{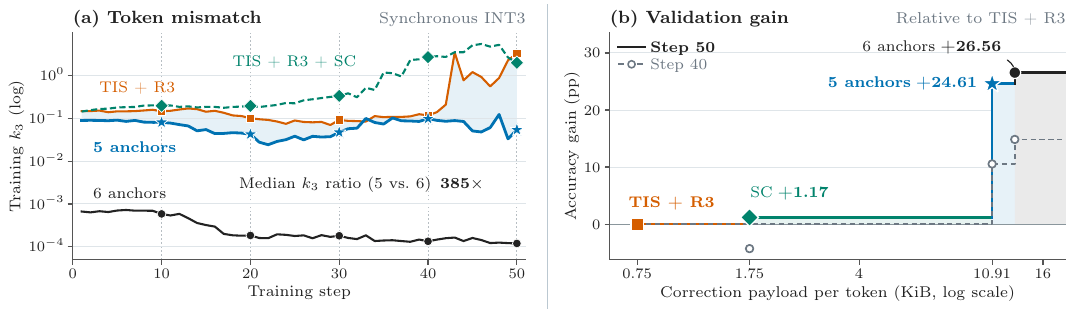}
\caption{\textbf{Token discrepancy and validation accuracy at different communication budgets.} (a) Sampled-token discrepancy in the four original INT3 runs in Table~\ref{tab:online50}. (b) The staircase traces the largest observed gain over TIS and R3 alone at each budget. All runs retain both corrections. Filled markers show step~50 and open circles show step~40. Payload counts correction tensors at the trainer interface (Appendix~\ref{app:costs}).}
\label{fig:traffic}
\end{figure}

On Qwen3-30B-A3B, R3 requires 0.75\,KiB per prediction position at the trainer interface. Adding top-128 SC raises the total to 1.75\,KiB, compared with 10.91\,KiB for R3 with five Had-INT8 anchors. At this higher cost, both layouts improved mean screened DAPO accuracy over SC128 (Table~\ref{tab:closedloop}). In the original 50-step INT3 study~(Figure~\ref{fig:traffic}), sending the layer-48 state to the output head cost another 2.03\,KiB per position. With this sixth anchor, median $k_3$ fell by a factor of 385 while the number of correct answers rose by five out of 256.

Five Had-INT8 anchors occupy 650 bytes per 128 channels, 15.4\% less than three BF16 anchors. When the largest block fits in memory, reusing anchors as checkpoints saves one decoder forward pass relative to full recomputation (Algorithm~\ref{alg:1f1b}). If a backward pass costs twice a forward pass, this reduces decoder FLOPs by 25\%, excluding generation, capture, coding and transfer.

\FloatBarrier
\section{Related Work}
\label{sec:related}

\noindent\textbf{Policy correction.}
Distributed RL systems for reasoning~\cite{guo2025deepseekr1,shao2024deepseekmath,yu2025dapo} separate generation~\cite{kwon2023vllm,zheng2024sglang} from training~\cite{sheng2024hybridflow} and synchronize weights to limit policy lag~\cite{fu2025areal,zhong2025streamrl,li2026refresh}. To correct for differences in token probabilities, TIS caps importance weights~\cite{yao2025tis}, while score centering subtracts the expected score under the sampler at each prefix~\cite{scorecentering2026}. For asynchronous RL, REINFORCE-K~\cite{hu2026reinforcek} retains unclipped importance weights and penalizes differences between learner and rollout log probabilities. This penalty changes the output gradient, whereas activation replay changes the states through which it propagates. We test the two together in Appendix~\ref{app:rk}.

\noindent\textbf{Numerical consistency.}
Even at fixed weights, the sampler and trainer can disagree because their kernels use different arithmetic or reduction orders. Aligning precision~\cite{xi2026jetrl} or coordinating kernels~\cite{he2025nondeterminism,vllm2026bitwise,zhu2026unimatch} addresses this discrepancy directly. \citet{guo2026zeromismatch} reproduced DeepSeek-V4.1-Flash forward passes bit for bit across GB200 and H200. Router replay~\cite{zheng2025r3} aligns expert choices but need not reproduce expert inputs. We hold those choices fixed and vary which hidden states the two engines share.

\noindent\textbf{Activation reuse.}
Sampler Replay~\cite{samplerreplay2026} stores every layer output for straight-through differentiation~\cite{bengio2013ste}, and \citet{giraldo2026resets} study sparse resets under quantization. In conventional checkpointing, the trainer saves block inputs from its own forward pass for recomputation during backpropagation~\cite{chen2016sublinear,korthikanti2022recomputation}. Other systems compress activations, reuse prefixes or exploit sparsity~\cite{chen2021actnn,li2026prefixflow,hu2026canonsparse}. In \method{}, the sampler supplies the checkpoints. The trainer can evaluate the suffix from the layer-40 anchor before running layers 33--40 from the layer-32 anchor to compute their derivatives (Figure~\ref{fig:arch}). With shared caches, recurrence or multiple residual streams~\cite{gemma4e4b2026,nemotron3nano2025,xie2026mhc,qwen4moe2026}, a single hidden vector may omit inputs the next block needs.

\section{Conclusion}
\label{sec:conclusion}

The states needed to reproduce a loss do not necessarily suffice to reproduce its gradient. On Qwen3, two layouts sharing the same layer-40 state agreed bit for bit on sampled log probabilities, loss and output-head gradients. Moving the four earlier anchors changed where the trainer evaluated local derivatives. At the same communication cost, spacing those anchors rather than clustering them reduced mean policy-gradient error relative to dense replay from 10.78\% to 1.79\%. Spacing reduced error on all 34 mixed-reward questions.

That comparison holds responses and advantages fixed. In online training, each policy samples the responses for its next update. With INT3 rollouts, spacing led in screened DAPO accuracy on all three shuffles at step~40. At step~60, clustering led on two, and both layouts outperformed TIS and R3 alone on average. Our results favor even spacing when the goal is to approximate the gradient of dense replay. For online learning, the choice of layout requires comparing the resulting policies at the intended training horizon.

\clearpage
\small
\renewcommand{\bibfont}{\linespread{1}\small}
\setlength{\bibsep}{.08\baselineskip}
\AddToHook{cmd/thebibliography/after}{%
  \setlength{\rightskip}{0pt plus 2.5em}%
  \setlength{\parfillskip}{0pt plus .42\linewidth}%
  \hyphenpenalty=500\relax
}
\bibliographystyle{unsrtnat}
\bibliography{references}

\FloatBarrier
\appendix
\setcounter{topnumber}{4}
\setcounter{totalnumber}{5}
\renewcommand{\topfraction}{0.9}
\renewcommand{\textfraction}{0.08}
\linespread{1.07}\normalsize
\newcommand{\appdata}{\datatablesetup\setlength{\tabcolsep}{2.2pt}\renewcommand{\arraystretch}{1.17}}
\newcommand{\apcell}[3]{%
  \begingroup\setlength{\fboxsep}{0pt}%
  \colorbox{#1!#2}{\makebox[\linewidth]{\rule[-3pt]{0pt}{11.8pt}#3}}\endgroup}
\newcommand{\apacc}[2]{\apcell{replayblue}{#1}{#2}}
\newcommand{\apdrop}[2]{\apcell{replayorange}{#1}{#2}}
\newcommand{\apdelta}[1]{%
  \ifnum#1>0\relax\apcell{replayblue}{16}{\scriptsize$#1$}%
  \else\apcell{replayorange}{15}{\scriptsize$#1$}\fi}
\newcommand{\apkey}[1]{\textcolor{replayblue}{\tbkey{#1}}}
\newcommand{\aplayer}[1]{\begingroup\setlength{\fboxsep}{0pt}\colorbox{tablegroup}{\makebox[13pt]{\rule[-2.5pt]{0pt}{10.6pt}#1}}\endgroup}
\newcommand{\apterm}[1]{\begingroup\setlength{\fboxsep}{0pt}\colorbox{replayblue!16}{\makebox[13pt]{\rule[-2.5pt]{0pt}{10.6pt}\apkey{#1}}}\endgroup}

\section{Cross-GPU Experimental Details and Model Specifications}
\label{app:source}

\subsection{Output Versus Gradient Fidelity on Qwen3-30B-A3B}
\label{sec:sourcegrad}

We differentiate the full-vocabulary log loss of the correct option in BF16 on two matched B200--H100 NVL pairs in both directions, using source routes and the cuts in Table~\ref{tab:models} (10,000 paired prompt resamples).

\begin{table}[!htbp]
\centering
\appdata
\begin{tabularx}{\linewidth}{L *{8}{N{41pt}}}
\toprule
&\multicolumn{4}{c}{\tbkey{B200 $\to$ H100 NVL}} &\multicolumn{4}{c}{\tbkey{H100 NVL $\to$ B200}}\\
\cmidrule(lr){2-5}\cmidrule(lr){6-9}
&\multicolumn{2}{c}{BF16} &\multicolumn{2}{c}{INT8} &\multicolumn{2}{c}{BF16} &\multicolumn{2}{c}{INT8}\\
\cmidrule(lr){2-3}\cmidrule(lr){4-5}\cmidrule(lr){6-7}\cmidrule(lr){8-9}
Replay & TV & $E$ & TV & $E$ & TV & $E$ & TV & $E$\\
\midrule
\rowsgrad
\bottomrule
\end{tabularx}
\tbnote{Native execution and expert routing send no activations. Their entries apply to both formats. Blue marks gradient error for five evenly spaced anchors. Green marks exact output agreement on all 16 prompts.}
\caption{\textbf{Query gradients can differ even when layer-48 replay in BF16 recovers the logits exactly.} TV is full-vocabulary total variation and $E$ is relative query-gradient error through layer~40, averaged over 16 prompts against the source GPU.}
\label{tab:grad}
\end{table}

\begin{table}[!htbp]
\centering
\appdata
\begin{tabularx}{\linewidth}{L N{44pt} *{3}{N{76pt}} N{70pt}}
\toprule
\multicolumn{2}{l}{\tbkey{Transfer}} & \multicolumn{3}{c}{\tbkey{Reduction in gradient error with $B$}} & Same GPU\\
\cmidrule(lr){1-2}\cmidrule(lr){3-5}\cmidrule(lr){6-6}
Source $\to$ trainer & Codec & Routes $-B$ & Layer 40 $-B$ & Late five $-B$ & $E_B$\\
\midrule
\rowseffects
\bottomrule
\end{tabularx}
\tbnote{Blue marks differences whose paired 95\% bootstrap intervals lie above zero. H100 denotes H100 NVL.}
\caption{\textbf{Spacing improves on late placement in BF16.} Positive differences favor five evenly spaced anchors ($B$). The last column measures error when the source GPU also performs replay.}
\label{tab:contrasts}
\end{table}

\begin{figure}[!htbp]
\centering
\includegraphics[width=\linewidth]{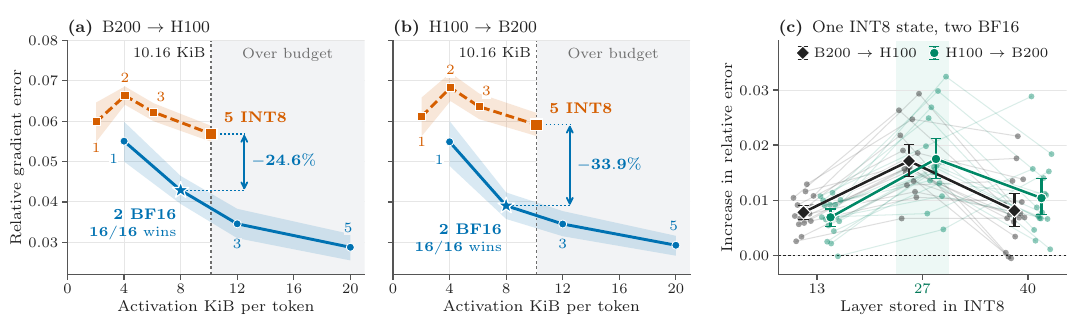}
\caption{\textbf{Two BF16 states outperform five INT8 states on the 16 arithmetic prompts.} (a,b) Mean relative query-gradient error for layouts ending at layer 40. Gray marks costs above 10,400 bytes per token. (c) Error increase from compressing one of three BF16 anchors. Faint lines link measurements on the same prompt. Bands and whiskers show 95\% bootstrap intervals for the mean across prompts.}
\label{fig:allocation}
\end{figure}

\FloatBarrier
At $b=40$, spacing reduced BF16 gradient error on 15 of 16 prompts per direction with one tie, despite identical logits. Replaying layer~48 alone matched source logits with over three times the gradient error of dense replay (post hoc, Tables~\ref{tab:grad} and~\ref{tab:contrasts}). Two BF16 states gave lower error than five INT8 states on every prompt. Among layers 13, 27 and 40, quantizing only layer~27 caused the largest error in both directions (Figure~\ref{fig:allocation}).

\subsection{Boundary Completeness Across Decoder Architectures}
\label{sec:architectures}

On 32 arithmetic prompts per model (Figure~\ref{fig:models}), Gemma~4 needs window KV at layer~23 and both caches at layer~24. Omitting both changed every final logit vector despite 29 matching greedy choices. We compare Qwen4's four streams with their broadcast mean at layer~33. For Nemotron~3 Nano with perturbed expert inputs through layer~43 and fixed routes, spacing lowers layer-output derivative error on all 32 prompts.

\subsection{Model Specifications and Full-Prompt Errors}
\label{app:cross}

We sample 128 prompts per task without solutions or truncation (at most 2,400 characters) from DAPO-Math-17k and Nemotron-RL~\cite{dapomath,nemotroncode}. Both GPUs differentiate the log loss of a shared target drawn from an equal mixture of their native next-token distributions. We use 10,000 paired prompt resamples. In Table~\ref{tab:cross}, five Had-INT8 states ($B_8$) use 650 bytes per 128 channels versus 512 for two BF16 states ($P$). Qwen4 sends all four streams, selects sparse attention locally and runs the frozen $n$-gram lookup on the host.

\begin{table}[!htbp]
\centering
\appdata
\setlength{\tabcolsep}{1.75pt}
\renewcommand{\arraystretch}{1.27}
\begin{tabularx}{\linewidth}{L N{61pt} N{25pt} N{16pt} N{36pt} N{77pt} N{34pt} N{77pt} N{29pt}}
\toprule
\multicolumn{2}{l}{\tbkey{Decoder}} &\multicolumn{3}{c}{\tbkey{Prefix geometry}} &\multicolumn{3}{c}{\tbkey{Anchor layers}} & KiB\\
\cmidrule(lr){1-2}\cmidrule(lr){3-5}\cmidrule(lr){6-8}\cmidrule(lr){9-9}
Model & Architecture & $b/L$ & $Q$ & $C\to B$ & Spaced ($B$) & Pair ($P$) & Clustered ($C$) & $B$\\
\midrule
\rowsanchors
\bottomrule
\end{tabularx}
\tbnote{$b/L$ gives the cut and depth, $Q$ the full-attention query count through $b$. The arrow compares the longest prefix segments. Payload excludes expert indices.}
\caption{\textbf{Spacing shortens the longest prefix segment in all seven decoders.} Blue marks the common terminal layer. The last column gives the five-state BF16 payload per input position.}
\label{tab:models}
\end{table}

\begin{table}[!htbp]
\centering
\appdata
\setlength{\tabcolsep}{1.3pt}
\renewcommand{\arraystretch}{1.13}
\begin{tabularx}{\linewidth}{L N{23pt} *{2}{N{23pt} N{23pt} N{63pt} N{60pt}}}
\toprule
\multicolumn{2}{l}{\tbkey{Full prompts}} & \multicolumn{4}{c}{\tbkey{B200 $\to$ H100}} & \multicolumn{4}{c}{\tbkey{H100 $\to$ B200}}\\
\cmidrule(lr){1-2}\cmidrule(lr){3-6}\cmidrule(lr){7-10}
Model & Task & $E_R$ & \textcolor{replayblue}{$E_B$} & $C-B$ & $B_8-P$ & $E_R$ & \textcolor{replayblue}{$E_B$} & $C-B$ & $B_8-P$\\
\midrule
\rowscross
\bottomrule
\end{tabularx}
\tbnote{$E$ is mean relative query-gradient error. $R$ replays expert indices when available. $B$ adds five spaced BF16 states. Blue and orange shading mark paired 95\% intervals above and below zero, respectively. Smaller type gives one bootstrap SE.}
\caption{\textbf{Full-prompt gradient errors for Figure~\ref{fig:cross}a,b.} Each row covers 128 prompts. Positive differences favor spacing five BF16 states ($C-B$) or replacing five INT8 states with two BF16 states ($B_8-P$).}
\label{tab:cross}
\end{table}

\FloatBarrier
\section{Gradient Error and Anchor Placement}
\label{app:math}

\theoremstyle{definition}
\newtheorem{replayprop}{Proposition}
\newtheorem{replaythm}{Theorem}
\newtheorem{replaycor}{Corollary}

\definecolor{plateOrange}{HTML}{D55E00}
\definecolor{plateGreen}{HTML}{00836C}
\definecolor{plateInk}{HTML}{222222}
\tikzset{
  plate/.style={x=1pt,y=1pt,line cap=round,line join=round,
    font=\fontfamily{cmr}\fontsize{8}{9}\selectfont,text=plateInk,
    every node/.style={inner sep=1pt}},
  platehead/.style={anchor=west,font=\fontfamily{cmr}\fontsize{8}{10}\selectfont},
  platearrow/.style={-{Stealth[length=4.6pt,width=4pt]},line width=1.05pt},
  plateguide/.style={draw=plateInk!65,line width=.65pt,dash pattern=on .65pt off 1.65pt}
}

\subsection{A Shared State and Different Tangents}
\label{app:tangent}

An anchor fixes the value of a state at the current weights $\theta_0$, but not how that state responds
to a change in the weights. Compare layouts $U,V$ on one trainer with the same trajectory, routes,
complete terminal state and deterministic suffix as in Eq.~\eqref{eq:boundary}. Let $x_i^X$ be the state after
any substitution at layer~$i$ in layout $X$. Freezing the straight-through offset defines a local surrogate:
\[
 c_i^X=x_i^X-f_i(x_{i-1}^X,\theta_0),\qquad
 H_i^X(\theta)=f_i(H_{i-1}^X(\theta),\theta)+c_i^X .
\]
The offset is zero away from anchors. Starting from the common embedding map, induction gives
$H_i^X(\theta_0)=x_i^X$. Differentiating with the offsets held constant gives exactly the STE Jacobian $J_i^X$.
We work on a fixed smooth branch; for a discrete operation we use the local affine map specified by its
backward rule. This construction describes the derivative used in training, not a derivative of rounding.

The graphs of $H_b^U$ and $H_b^V$ meet at $(\theta_0,\widehat h_b)$. A weight perturbation $u$ gives
tangents $(u,J_b^Uu)$ and $(u,J_b^Vu)$. The loss tests their state components against the same $\delta_b$.

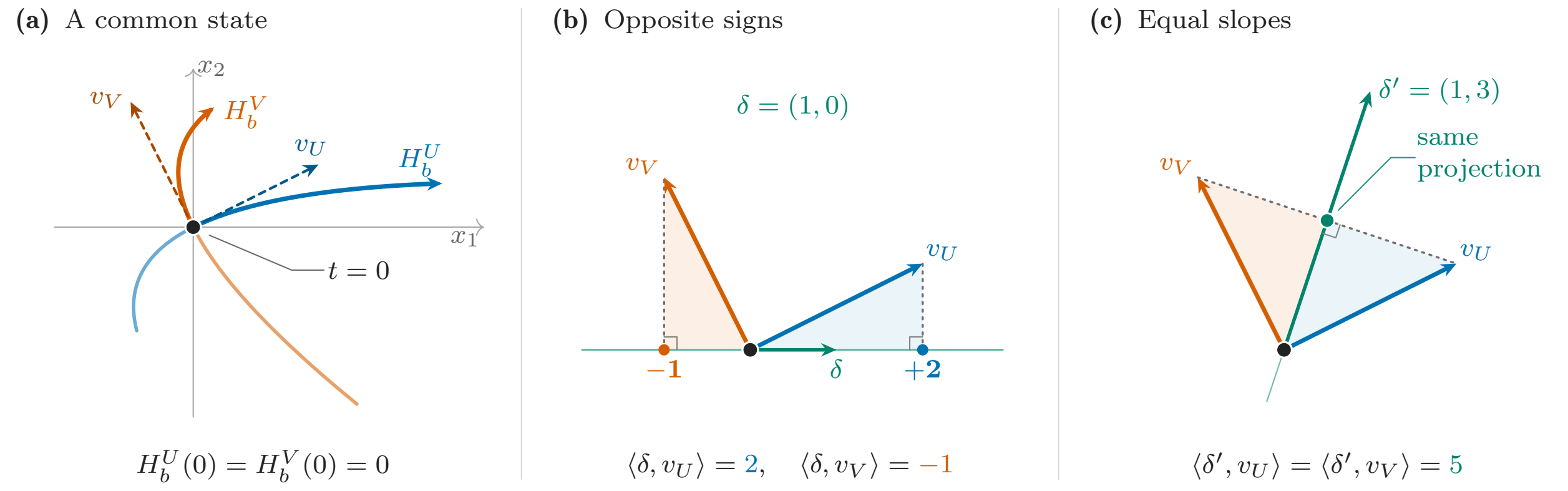
\begin{figure}[t]
\centering
\begin{tikzpicture}[plate]
\path[use as bounding box] (0,0) rectangle (476,148);
\node[platehead] at (2,141)   {\textbf{(a)}\enspace A common state};
\node[platehead] at (164,141) {\textbf{(b)}\enspace Opposite signs};
\node[platehead] at (326,141) {\textbf{(c)}\enspace Equal slopes};
\foreach \x in {156,318} \draw[black!15,line width=.4pt] (\x,3)--(\x,145);
\begin{scope}[shift={(57,79)},x=27pt,y=27pt]
  \draw[gray!68,thin,->] (-1.55,0)--(3.25,0) node[below left,text=gray!80!black] {$x_1$};
  \draw[gray!68,thin,->] (0,-2.12)--(0,1.77) node[right,text=gray!80!black] {$x_2$};
  \foreach \dx/\dy/\col in {2/1/replayblue,-1/2/plateOrange}{
    \draw[\col!58,line width=1.05pt] plot[domain=-.82:0,samples=36,variable=\t]
      ({\dx*\t+1.5*\t*\t},{\dy*\t-.5*\t*\t});
    \draw[platearrow,\col,line width=1.35pt] plot[domain=0:.85,samples=36,variable=\t]
      ({\dx*\t+1.5*\t*\t},{\dy*\t-.5*\t*\t});
    \draw[platearrow,\col!78!black,dash pattern=on 2pt off 1.7pt,line width=.8pt]
      (0,0)--({.70*\dx},{.70*\dy});
  }
  \node[text=replayblue,above] at (2.54,.52) {$H_b^U$};
  \node[text=plateOrange,right] at (.29,1.28) {$H_b^V$};
  \node[text=replayblue!80!black,above] at (1.32,.76) {$v_U$};
  \node[text=plateOrange!80!black,left] at (-.72,1.42) {$v_V$};
  \filldraw[fill=plateInk,draw=white,line width=.6pt] (0,0) circle[radius=2.35pt];
  \draw[plateInk!65,thin] (.18,-.09)--(1.10,-.48)--(1.46,-.48)
    node[right,text=plateInk] {$t=0$};
\end{scope}
\node at (78,7) {$H_b^U(0)=H_b^V(0)=0$};

\foreach \x/\angle in {225/0,386/1}{
  \begin{scope}[shift={(\x,42)},x=26pt,y=26pt]
    \coordinate (O) at (0,0);
    \coordinate (U) at (2,1);
    \coordinate (V) at (-1,2);
    \ifnum\angle=0
      \fill[replayblue!8] (O)--(U)--(2,0)--cycle;
      \fill[plateOrange!10] (O)--(V)--(-1,0)--cycle;
      \draw[plateGreen!60,line width=.6pt] (-1.95,0)--(2.93,0);
      \foreach \s/\h/\val/\col in {-1/2/{-1}/plateOrange,2/1/{+2}/replayblue}{
        \draw[plateguide] (\s,0)--(\s,\h);
        \draw[plateInk!55,thin] (\s,.15)--({\s-.15*sign(\s)},.15)--({\s-.15*sign(\s)},0);
        \fill[\col] (\s,0) circle[radius=1.7pt] node[below=2pt,text=\col] {$\mathbf{\val}$};
      }
      \draw[platearrow,plateGreen] (O)--(1,0) node[below=1.5pt,text=plateGreen] {$\delta$};
      \node[text=plateGreen] at (.50,2.82) {$\delta=(1,0)$};
    \else
      \coordinate (P) at (.5,1.5);
      \fill[replayblue!8] (O)--(U)--(P)--cycle;
      \fill[plateOrange!10] (O)--(V)--(P)--cycle;
      \draw[plateGreen!55,thin] (-.20,-.60)--(O);
      \draw[platearrow,plateGreen] (O)--(1,3) node[right=1pt,text=plateGreen] {$\delta'=(1,3)$};
      \draw[plateguide] (V)--(U);
      \draw[plateInk!55,thin] (.65,1.45)--(.60,1.30)--(.45,1.35);
      \filldraw[fill=plateGreen,draw=white,line width=.55pt] (P) circle[radius=2.2pt];
      \draw[plateGreen!85,thin] (.63,1.62)--(1.24,2.23)--(1.52,2.23);
      \node[anchor=west,align=left,text=plateGreen] at (1.5,2.23) {same\\projection};
    \fi
    \draw[platearrow,replayblue,line width=1.3pt] (O)--(U) node[above right=-.6pt,text=replayblue] {$v_U$};
    \draw[platearrow,plateOrange,line width=1.3pt] (O)--(V) node[above left=-.6pt,text=plateOrange] {$v_V$};
    \filldraw[fill=plateInk,draw=white,line width=.6pt] (O) circle[radius=2.35pt];
  \end{scope}
}
\node at (237,7) {$\langle\delta,v_U\rangle=\textcolor{replayblue}{2},\quad
                     \langle\delta,v_V\rangle=\textcolor{plateOrange}{-1}$};
\node at (399,7) {$\langle\delta',v_U\rangle=\langle\delta',v_V\rangle=\textcolor{plateGreen}{5}$};
\end{tikzpicture}\unskip\par
\caption{\textbf{Two paths through the same state can have different loss derivatives.} (a) The paths meet at the origin.
Dashed arrows show their tangents at reduced scale. (b,c) Dotted lines project the same vectors onto
two loss directions. Multiply each signed projection length by the norm of the loss gradient to obtain the slope.}
\label{fig:pullback}
\end{figure}

\Needspace{6\baselineskip}
In Figure~\ref{fig:pullback}, the first layer outputs a scalar parameter $t$. At $t=0$, layout $U$ replaces
this output by one and $V$ leaves it unchanged. The next layer computes $f(z)=(3z^2/2-z,\,2z-z^2/2)$.
Both layouts reset its output to zero. Freezing the offsets gives the paths and their velocities at $t=0$:
\[
 H_b^U(t)=f(1+t)-f(1),\qquad H_b^V(t)=f(t)-f(0),\qquad
 v_U=f'(1)=(2,1),\quad v_V=f'(0)=(-1,2).
\]
For the linear loss $\ell(x)=\langle\delta,x\rangle$ with $\delta=(1,0)$, the slopes are $2$ and $-1$.
Changing only the loss gradient to $\delta'=(1,3)$ makes both slopes equal to $5$: the velocity difference
$(3,-1)$ is perpendicular to $\delta'$.

\begin{replayprop}[Loss sensitivity]
\label{prop:pullback}
Let $g_X=(J_b^X)^\top\delta_b$ be the prefix contribution to the parameter gradient for a common boundary
derivative $\delta_b$. In Euclidean norm,
\[
 \|g_U-g_V\|_2
 =\max_{\|u\|_2\le1}\big|\langle\delta_b,(J_b^U-J_b^V)u\rangle\big| .
\]
\end{replayprop}
\begin{proof}
The inner product equals $\langle g_U-g_V,u\rangle$. Cauchy--Schwarz gives the upper bound, attained
by the normalized gradient difference if it is nonzero. Otherwise every direction gives zero.
\end{proof}
Restricting $u$ to query weights gives the norm of the query-gradient difference. A single loss does not
identify the entire tangent space. The projection in Figure~\ref{fig:pullback} acts on tangent vectors;
it does not imply that replay projects activations onto a data manifold.

\subsection{Layerwise Decomposition of the Gradient Difference}
\label{app:decomp}

\begin{figure}[H]
\centering
\begin{tikzpicture}[plate]
\path[use as bounding box] (0,0) rectangle (476,187);
\node[platehead] at (2,179) {\textbf{(a)}\enspace Layer inputs and parameter gradients};
\node[platehead] at (312,179) {\textbf{(b)}\enspace Three orthogonal increments};
\draw[black!15,line width=.4pt] (301,5)--(301,183);
\begin{scope}[shift={(26,48)},x=32pt,y=32pt]
  \fill[replayblue!8] (0,0) rectangle (8,1);
  \fill[plateOrange!12] (3,1) rectangle (6,2);
  \begin{scope}
    \clip (3,1) rectangle (6,2);
    \foreach \j in {0,...,31} {
      \draw[plateOrange!44,line width=.35pt] ({2+.13*\j},1)--({3+.13*\j},2);
    }
  \end{scope}
  \foreach \i in {0,...,8}{
    \draw[replayblue!33,line width=.45pt] (\i,0)--(\i,1);
    \ifnum\i>0
      \node at (\i-.5,-.32) {$g_{\i}$};
    \fi
  }
  \draw[plateInk!65,line width=.55pt] (0,0)--(8,0);
  \foreach \y in {0,1,2} \node[anchor=east] at (-.2,\y) {$\y$};
  \draw[plateInk!25,densely dotted] (0,2)--(3,2);
  \draw[replayblue,line width=.85pt,dash pattern=on 2pt off 2pt] (3,1)--(6,1);
  \draw[replayblue,line width=1.15pt] (0,1)--(3,1) (6,1)--(8,1);
  \draw[plateOrange,line width=1.2pt] (3,2)--(6,2);
  \foreach \x in {4,5} \draw[plateOrange!68,thin] (\x,1)--(\x,2);
  \foreach \x in {0,1,2,6,7,8}
    \filldraw[draw=white,fill=replayblue,line width=.45pt] (\x,1) circle[radius=2.35pt];
  \foreach \x in {3,4,5}
    \filldraw[draw=white,fill=plateOrange,line width=.45pt] (\x,2) circle[radius=2.35pt];
  \draw[plateOrange,fill=white,line width=.95pt] (3,1) circle[radius=2.25pt];
  \draw[plateOrange,fill=white,line width=.95pt] (6,2) circle[radius=2.25pt];
  \draw[platearrow,plateOrange,shorten <=2.8pt,shorten >=3pt] (3,1)--(3,2);
  \draw[platearrow,plateGreen,shorten <=2.8pt,shorten >=3pt] (6,2)--(6,1);
  \node[anchor=east,text=plateOrange!92!black] at (2.82,1.5) {offset $+1$};
  \node[anchor=west,text=plateGreen!86!black] at (6.17,1.5) {reset};
  \node[text=plateOrange!90!black,anchor=east] at (2.87,2.19) {$x_3=2$};
  \node[text=plateGreen!86!black,anchor=west] at (6.07,.67) {$x_6=1$};
  \node[text=replayblue!90!black,fill=replayblue!8] at (1.5,.49) {dense replay};
  \node[text=plateOrange!90!black] at (4.5,2.75)
    {$\overbrace{\hspace{94pt}}^{\displaystyle\Delta g_4=\Delta g_5=\Delta g_6=1}$};
  \node at (4,-1.09) {$g_S-g_D=(0,0,0,\textcolor{plateOrange}{\mathbf{1},\mathbf{1},\mathbf{1}},0,0)$};
\end{scope}
\begin{scope}[shift={(336,58)}]
  \coordinate (O) at (0,0);
  \coordinate (X) at (65,-16);
  \coordinate (Y) at (49,21);
  \coordinate (Z) at (0,77);
  \coordinate (Q) at (114,5);
  \coordinate (P) at (114,82);
  \fill[replayblue!6] (O)--(X)--(Q)--(Y)--cycle;
  \fill[plateOrange!12] (O)--(Q)--(P)--cycle;
  \draw[plateInk!55,line width=.6pt] (O)--(Z)--(65,61)--(X)
    (Z)--(49,98)--(P)--(65,61);
  \draw[plateInk!38,line width=.55pt,dash pattern=on 2pt off 1.8pt]
    (O)--(Y)--(Q) (Y)--(49,98);
  \draw[plateOrange,line width=1pt] (O)--(X)--(Q)--(P);
  \draw[replayblue,line width=.9pt,dash pattern=on 3pt off 1.6pt] (O)--(Q);
  \draw[plateInk!72,line width=.5pt] (108,4.74)--(108,10.74)--(114,11);
  \draw[platearrow,plateOrange!84!black,line width=1.45pt,shorten >=2pt] (O)--(P);
  \node[below=2pt,text=plateOrange!88!black] at (32.5,-8) {$1$};
  \node[below right=1pt,text=plateOrange!88!black] at (89.5,-5.5) {$1$};
  \node[right=2pt,text=plateOrange!88!black] at (114,43.5) {$1$};
  \node[above=1pt,rotate=2.51,text=replayblue] at (54,2.37) {$\sqrt{2}$};
  \node[above=1.8pt,rotate=35.73,text=plateOrange!86!black] at (38,27.33) {$\sqrt{3}$};
  \fill[plateInk] (O) circle[radius=2pt] node[below left=1pt] {$0$};
  \fill[plateOrange] (P) circle[radius=2.2pt] node[above=6pt] {$(1,1,1)$};
  \node at (57,-45) {$\|g_S-g_D\|_2=\sqrt{1^2+1^2+1^2}=\textcolor{plateOrange}{\sqrt{3}}$};
\end{scope}
\end{tikzpicture}\unskip\par
\caption{\textbf{A reset after layer 6 protects the gradient at layer 7.}
(a) The filled dot at the left of each column sets its height: $g_{S,6}=x_5=2$ but $g_{S,7}=x_6=1$.
(b) The three unit increments form the diagonal of a unit cube.}
\label{fig:reset}
\end{figure}
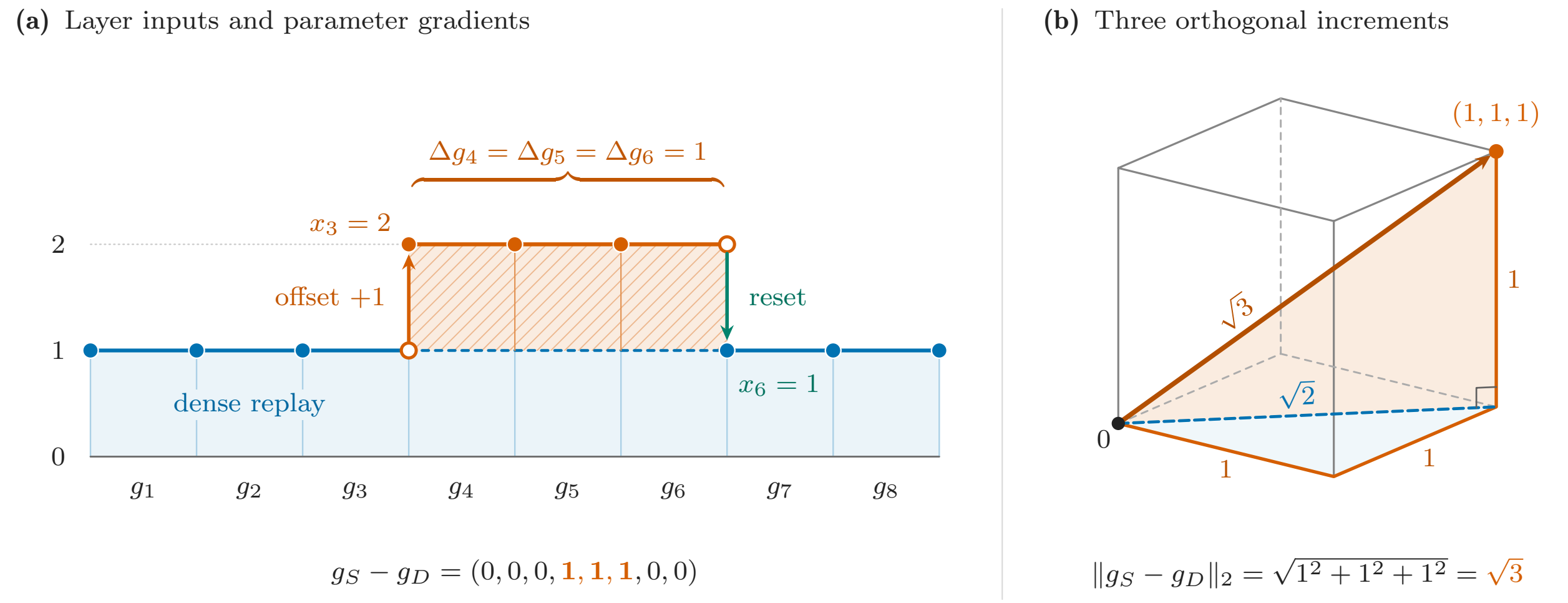

Compare sparse ($S$) and dense ($D$) replay. Let $A_i^X$ and $B_i^X$ denote the local derivatives of $f_i$
with respect to its input and the full parameter vector at $(x_{i-1}^X,\theta_0)$. The latter convention
allows shared weights. Write $\Delta$ for sparse minus dense. Subtracting the two recursions
$J_i^X=A_i^XJ_{i-1}^X+B_i^X$ gives
\[
 \Delta J_i=A_i^D\Delta J_{i-1}+R_i,\qquad
 R_i=\Delta A_i J_{i-1}^S+\Delta B_i .
\]
Set $\delta_b^D=\delta_b$ and $\delta_{i-1}^D=(A_i^D)^\top\delta_i^D$. Multiplication by the dense adjoint
turns the first term into $(\Delta J_{i-1})^\top\delta_{i-1}^D$. Summing the resulting differences
from $\Delta J_0=0$ yields
\begin{equation}
 g_S-g_D=\sum_{i=1}^b R_i^\top\delta_i^D
 =\sum_{i=1}^b\left[(J_{i-1}^S)^\top\Delta A_i^\top\delta_i^D+\Delta B_i^\top\delta_i^D\right].
 \label{eq:replay-sum}
\end{equation}
The first term carries the input-gradient discrepancy $\Delta A_i^\top\delta_i^D$ back to earlier parameters.
The restart test in Appendix~\ref{app:cachedchecks} measures this discrepancy before multiplication by
$(J_{i-1}^S)^\top$. The second term can survive even if $\Delta A_i=0$ at every layer, as in Figure~\ref{fig:reset}.

\Needspace{16\baselineskip}
\subsection{Error Accumulation Between Anchors}
\label{app:drift}

Consider $f_i(x)=(1+\theta_i)x+\mathbf{1}_{i=k}$ at $\theta=0$. Set the input and terminal derivative to one.
Dense replay resets every output to one; sparse replay does so only at anchors. Since $A_i^X=1$ and
resets pass derivatives unchanged, every adjoint is one. Thus $g_{X,i}=x_{i-1}^X$: the gradient records
the layer's \emph{input}, even when we replace its output.

\begin{figure}[H]
\centering
\begin{tikzpicture}[plate]
\path[use as bounding box] (0,0) rectangle (476,175);
\node[platehead] at (2,168)   {\textbf{(a)}\enspace No interior anchor};
\node[platehead] at (164,168) {\textbf{(b)}\enspace Cut after layer 6};
\node[platehead] at (326,168) {\textbf{(c)}\enspace Cut after layer 4};
\foreach \x in {156,318} \draw[black!15,line width=.4pt] (\x,3)--(\x,172);
\foreach \x/\cut/\col in {33/8/plateInk,195/6/plateOrange,357/4/replayblue}{
  \begin{scope}[shift={(\x,125)},x=12.5pt,y=-12.5pt]
    \foreach \a/\b in {0/\cut,\cut/8}{
      \ifnum\a<\b
        \path[fill=\col!8,draw=\col!85,line width=.75pt]
          (\a,-1.02) .. controls (\a,-2.13) and (\b,-2.13) .. (\b,-1.02);
        \node[text=\col!88!black] at ({(\a+\b)/2},-2.35)
          {$\mathbf{\the\numexpr\b-\a\relax}$};
        \filldraw[fill=white,draw=\col!90,line width=.9pt] (\a,-1.02) circle[radius=1.55pt];
        \filldraw[fill=white,draw=\col!90,line width=.9pt] (\b,-1.02) circle[radius=1.55pt];
      \fi
    }
    \node at (8.48,-.43) {$i$};
    \node[rotate=90] at (-1.56,4) {Source layer $k$};
    \foreach \i in {1,...,8}{
      \node at (\i-.5,-.43) {\scriptsize $\i$};
      \node at (-.47,\i-.5) {\scriptsize $\i$};
      \foreach \k in {1,...,8}{
        \ifnum\k<\i
          \pgfmathtruncatemacro{\removed}{(\k<=\cut)&&(\i>\cut)}
          \ifnum\removed=1
            \fill[plateGreen!8] (\i-1,\k-1) rectangle (\i,\k);
          \else
            \fill[\col!65] (\i-1,\k-1) rectangle (\i,\k);
          \fi
        \fi
      }
    }
    \ifnum\cut=6
      \fill[plateOrange] (3,2) rectangle (6,3);
      \draw[plateOrange!85!black,line width=.6pt,dash pattern=on 1.35pt off 1.35pt]
        (0,2.5)--(3,2.5);
    \fi
    \draw[white,line width=.72pt] (0,0) grid[step=12.5pt] (8,8);
    \draw[black!25,line width=.4pt] (0,8)--(0,0)--(8,0);
    \draw[plateInk!30,dashed,line width=.5pt] (0,0)--(8,8);
    \ifnum\cut<8
      \draw[plateGreen,line width=.8pt,dash pattern=on 2.2pt off 1.25pt]
        (\cut,0) rectangle (8,\cut);
      \node[text=plateGreen!88!black] at ({(8+\cut)/2},{\cut/2})
        {$\mathbf{\cut\mathbin{\times}\the\numexpr8-\cut\relax}$};
      \draw[\col,line width=.75pt] (\cut,0)--(\cut,-1.02);
      \fill[\col] (\cut,-1.02) circle[radius=2pt];
    \fi
    \pgfmathtruncatemacro{\leftcount}{\cut*(\cut-1)/2}
    \pgfmathtruncatemacro{\rightcount}{(8-\cut)*(7-\cut)/2}
    \pgfmathtruncatemacro{\total}{\leftcount+\rightcount}
    \node[align=center,text=\col!90!black] at (1.88,6.14)
      {\large $\mathbf{\total}$\\[-1pt]pairs};
    \ifnum\cut=8
      \node at (4,9.49) {$T_1(8)=1+2+\cdots+7=\mathbf{28}$};
    \else
      \node at (4,9.49) {$T_1(\cut)+T_1(\the\numexpr8-\cut\relax)=\leftcount+\rightcount
        =\textcolor{\col}{\mathbf{\total}}$};
    \fi
  \end{scope}
}
\end{tikzpicture}\unskip\par
\caption{\textbf{An anchor removes a rectangle of layer pairs.} Each arc spans one segment. At unit gain,
each square counts $W\eta$ for a discrepancy at $k$ that can reach the input of layer $i$. An exact reset
after $t$ removes all pairs $k\le t<i$ (green). The three dark squares in row 3 of (b) are in columns
4, 5 and 6, matching the three affected gradients in Figure~\ref{fig:reset}a.}
\label{fig:cut-areas}
\end{figure}
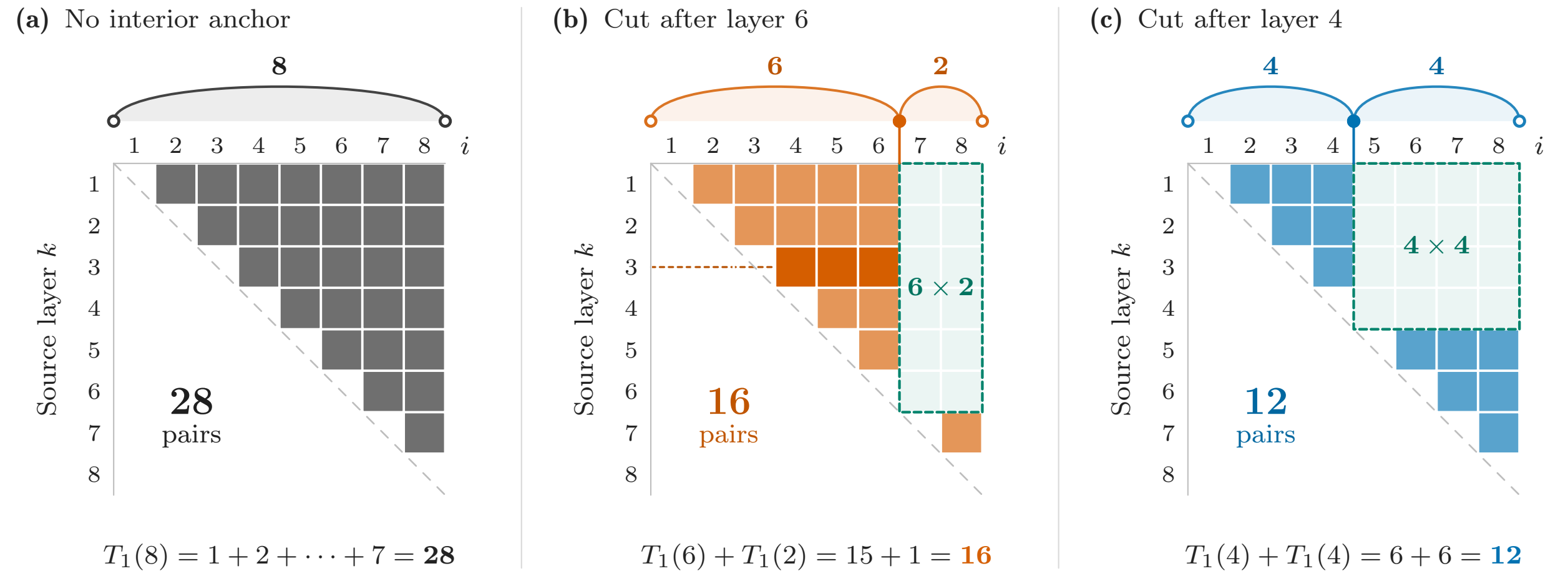

For a general decoder write $e_i=\|x_i^S-x_i^D\|_2$. Suppose the local derivatives obey
$\|\Delta A_i\|\le\alpha_i e_{i-1}$ and $\|\Delta B_i\|\le\beta_i e_{i-1}$ in induced norm.
Equation~\eqref{eq:replay-sum} and the triangle inequality give
\[
 \|g_S-g_D\|_2\le\sum_{i=1}^b W_i e_{i-1},\qquad
 W_i=\|\delta_i^D\|_2\big(\alpha_i\|J_{i-1}^S\|+\beta_i\big).
\]
Here $W_i$ bounds sensitivity to input drift. Within a segment $(a,c]$, assume $e_a\le q_a$ and
$e_i\le\lambda e_{i-1}+\eta$ for $a<i<c$, where $\lambda$ bounds the gain and $\eta$ bounds the error of one
layer recomputed from its dense input. Iteration gives $e_{a+r}\le\lambda^r q_a+\eta\sum_{m=0}^{r-1}\lambda^m$
for $0\le r<c-a$. With exact resets and unit gain, these bounds are $0,\eta,\ldots,(d-1)\eta$ in
a segment of length $d$. If $W_i\le W$, the segment contributes at most $W\eta$ times the triangular
number $T_1(d)=d(d-1)/2$ in Figure~\ref{fig:cut-areas}.

\Needspace{12\baselineskip}
\subsection{Optimal Spacing Under a Common Sensitivity Bound}
\label{app:spacing}

\begin{replaythm}[Balanced segments]
\label{thm:spacing}
Divide a prefix of depth $b$ into $C$ segments of positive integer lengths $d_j$.
Assume exact resets ($q_a=0$) and common nonnegative bounds $\lambda,\eta,W$ across layouts, with $W_i\le W$. Then
\begin{equation}
 \|g_S-g_D\|_2\le W\eta\sum_{j=1}^{C} T_\lambda(d_j),\qquad
 T_\lambda(d)=\sum_{r=0}^{d-1}\sum_{m=0}^{r-1}\lambda^m .
 \label{eq:replay-bound}
\end{equation}
For fixed $b$ and $C$, lengths differing by at most one minimize the right-hand side.
\end{replaythm}
\begin{proof}
Each segment uses inputs at distances $0,\ldots,d_j-1$ from its first state. Summing the drift bounds
gives Eq.~\eqref{eq:replay-bound}. The cost of extending a segment from $d$ to $d+1$ is
$T_\lambda(d+1)-T_\lambda(d)=\sum_{m=0}^{d-1}\lambda^m$, which is nondecreasing in $d$. Moving one
layer from a longer segment to a segment at least two layers shorter cannot increase the sum.
Repeating this exchange gives balanced lengths.
\end{proof}

\begin{replaycor}[Value of a cut]
At $\lambda=1$, $T_1(d)=d(d-1)/2$. Splitting a segment of length $d$ after $t$ layers reduces the
bound by $W\eta\,t(d-t)$, maximized at the integer or integers nearest the midpoint.
\end{replaycor}
\begin{proof}
Subtract the two triangular counts $T_1(t)$ and $T_1(d-t)$ from $T_1(d)$. The difference is the
area of the rectangle in Figure~\ref{fig:cut-areas}, namely $t(d-t)=d^2/4-(t-d/2)^2$.
\end{proof}

\Needspace{6\baselineskip}
\subsection{Error Location and Layout Rankings}
\label{app:counterexample}

\begin{figure}[H]
\centering
\begin{tikzpicture}[plate]
\path[use as bounding box] (0,0) rectangle (476,202);
\node[platehead] at (2,195)   {\textbf{(a)}\enspace Spaced $B$};
\node[platehead] at (171,195) {\textbf{(b)}\enspace Clustered $C$};
\node[platehead] at (341,195) {\textbf{(c)}\enspace Two defect locations};
\foreach \x in {163,332} \draw[black!15,line width=.4pt] (\x,3)--(\x,199);
\foreach \x/\layout/\col in {24/B/replayblue,193/C/plateOrange}{
  \begin{scope}[shift={(\x,151)},x=3.2pt,y=-3.2pt]
    \foreach \k in {1,...,40}{
      \if B\layout
        \pgfmathtruncatemacro{\a}{8*ceil(\k/8)}
      \else
        \pgfmathtruncatemacro{\a}{max(36,\k)}
      \fi
      \ifnum\k<\a
        \fill[\col!22] (\k,\k-1) rectangle (\a,\k);
      \fi
    }
    \draw[white,line width=.24pt] (0,0) grid[step=3.2pt] (40,40);
    \draw[plateInk!38,line width=.45pt] (0,40)--(0,0)--(40,0);
    \draw[plateInk!26,line width=.45pt,dashed] (0,0)--(40,40);
    \if B\layout
      \def\cuts{8,16,24,32,40}
    \else
      \def\cuts{36,37,38,39,40}
    \fi
    \foreach \a [remember=\a as \prev (initially 0)] in \cuts {
      \pgfmathsetmacro{\h}{min(5,0.55*(\a-\prev))}
      \path[draw=\col!85,fill=\col!8,line width=.7pt] (\prev,-3.55)
        ..controls (\prev,{-3.55-\h}) and (\a,{-3.55-\h})..(\a,-3.55);
      \fill[\col] (\a,-3.55) circle[radius=1.18pt];
    }
    \foreach \i in {1,8,16,24,32,40}{
      \node[text=plateInk!85] at (\i-.5,-1.47) {\scriptsize $\i$};
    }
    \node[text=plateInk] at (20,-10.1) {Receiving layer $i$};
    \node[rotate=90] at (-5.65,22) {Defect layer $k$};
    \foreach \k in {8,36}{
      \if B\layout
        \pgfmathtruncatemacro{\a}{8*ceil(\k/8)}
      \else
        \pgfmathtruncatemacro{\a}{max(36,\k)}
      \fi
      \node[anchor=east,text=plateGreen!85!black] at (-.54,\k-.5) {$\mathbf{\k}$};
      \draw[plateGreen!73,line width=.55pt,dash pattern=on 1.35pt off 1.35pt]
        (0,\k-.5)--(\k,\k-.5);
      \ifnum\k=\a
        \draw[plateGreen,fill=white,line width=.95pt] (\k,\k-.5) circle[radius=2pt];
        \node[anchor=west,text=plateGreen!90!black] at (\k+1,\k-.5) {$0$};
      \else
        \foreach \i in {\the\numexpr\k+1\relax,...,\a}
          \filldraw[fill=\col,draw=white,line width=.18pt] (\i-1,\k-1) rectangle (\i,\k);
        \draw[\col!90!black,line width=.55pt] (\k,\k-1)--(\a,\k-1);
        \node[above=1pt,text=\col!92!black] at ({(\k+\a)/2},\k-1)
          {$\mathbf{\the\numexpr\a-\k\relax}$};
      \fi
    }
    \if B\layout
      \node at (20,44.4) {$5\cdot 28=\textcolor{replayblue}{\mathbf{140}}$ pairs};
    \else
      \node at (20,44.4) {$36\cdot35/2=\textcolor{plateOrange}{\mathbf{630}}$ pairs};
    \fi
  \end{scope}
}
\foreach \y/\k/\bcount/\ccount/\bnorm/\cnorm in
  {165/8/0/28/0/{\sqrt{28}},79/36/4/0/2/0}{
  \begin{scope}[shift={(343,\y)}]
    \node[anchor=west,text=plateGreen!85!black] at (0,0) {$\mathbf{k=\k}$};
    \node at (62,0) {Affected inputs};
    \node[anchor=east] at (127,0) {Error};
    \draw[black!25,line width=.45pt] (0,-8)--(127,-8);
    \foreach \lab/\dy/\count/\err/\col in {B/-24/\bcount/\bnorm/replayblue,C/-49/\ccount/\cnorm/plateOrange}{
      \node[anchor=west,text=\col] at (1,\dy) {$\lab$};
      \ifnum\count>0
        \foreach \j in {1,...,\count}
          \fill[\col!85] ({21+2.64*(\j-1)},\dy-3.5) rectangle ++(2.26,7);
        \node[anchor=north west,text=\col!90!black] at (20,\dy-5)
          {\scriptsize layers $\the\numexpr\k+1\relax$--$\the\numexpr\k+\count\relax$};
      \else
        \draw[plateGreen,fill=white,line width=.95pt] (21,\dy) circle[radius=2pt];
        \node[anchor=west,text=plateGreen!85!black] at (26,\dy) {none};
      \fi
      \node[text=\col] at (116,\dy) {$\err$};
    }
  \end{scope}
}
\end{tikzpicture}\unskip\par
\caption{\textbf{The bound counts all squares; one defect selects a single row.}
For the layouts in Figure~\ref{fig:showcase}b, each dark square marks a gradient that changes by one in the
scalar chain. A ring marks an immediate reset. At $k=8$, only $C$ incurs error ($\sqrt{28}$ across 28 layers).
At $k=36$, only $B$ incurs error ($\sqrt{4}=2$ across four layers).}
\label{fig:defect}
\end{figure}
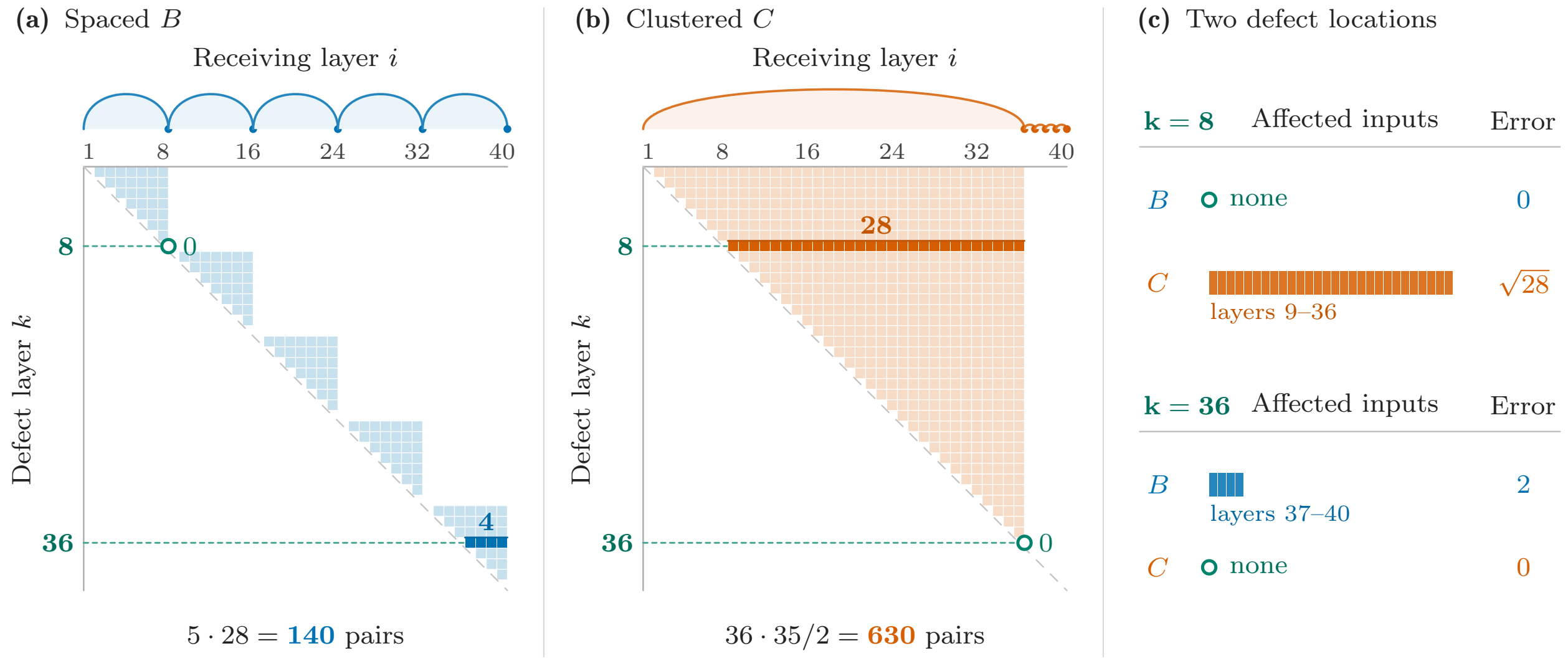

In the scalar chain of Figure~\ref{fig:reset}, let $a_X(k)$ be the first anchor at or after layer $k$ in layout $X$.
A unit defect at $k$ changes the inputs to layers $k+1,\ldots,a_X(k)$, so $n_X(k)=a_X(k)-k$ gradients
change by one. Figure~\ref{fig:defect} contrasts the length of a single row with the area of the entire diagram:
\[
 \underbrace{\|g_X-g_D\|_2^2=n_X(k)}_{\text{one unit defect at }k}
 \qquad\qquad
 \underbrace{\sum_j T_1(d_j)=\sum_{k=1}^b n_X(k)}_{\text{coefficient of }W\eta\text{ in the bound}} .
\]

Moving the defect reverses the ranking without changing either layout. The ratio $630/140=4.5$
compares coefficients in the bound, not gradient errors in the scalar example or in the model.

\Needspace{10\baselineskip}
\noindent
\begin{minipage}[c]{.645\linewidth}
\textbf{Dependence on the reference.}
Even with both gradients fixed, changing the reference can reverse their ranking. For midpoint
$m=(g_B+g_C)/2$ and reference $r$, expanding the squares gives
\[
 \|g_C-r\|_2^2-\|g_B-r\|_2^2=2\langle g_B-g_C,r-m\rangle .
\]
The sign changes across the perpendicular bisector. In the sketch,
$r$ is closer to $g_B$ and $r'$ to $g_C$. The bound uses dense replay,
whereas the cached sampler supplies a different reference in
Appendix~\ref{app:cachedchecks}. Neither comparison ranks online returns.
\end{minipage}\hfill
\begin{minipage}[c]{.34\linewidth}
\centering
\begin{tikzpicture}[plate]
\path[use as bounding box] (-79,-59) rectangle (79,59);
\coordinate (B) at (-48,0);
\coordinate (C) at (48,0);
\coordinate (R) at (-29,32);
\coordinate (Q) at (29,-32);
\shade[left color=white,right color=replayblue!8] (-77,-52) rectangle (0,52);
\shade[left color=plateOrange!8,right color=white] (0,-52) rectangle (77,52);
\draw[plateguide] (0,-52)--(0,52);
\draw[plateInk!68,line width=.6pt] (B)--(C) (0,5)--(5,5)--(5,0);
\foreach \x in {-24,24} \draw[plateInk!75,line width=.65pt] (\x-1,-2.4)--(\x+1,2.4);
\draw[replayblue!62,line width=.8pt,dash pattern=on 2.6pt off 1.9pt] (B)--(Q);
\draw[plateOrange!62,line width=.8pt,dash pattern=on 2.6pt off 1.9pt] (C)--(R);
\draw[replayblue,line width=1.35pt] (B)--(R);
\draw[plateOrange,line width=1.35pt] (C)--(Q);
\filldraw[draw=white,fill=replayblue,line width=.5pt] (B) circle[radius=2.7pt]
  node[left=3pt,text=replayblue] {$g_B$};
\filldraw[draw=white,fill=plateOrange,line width=.5pt] (C) circle[radius=2.7pt]
  node[right=3pt,text=plateOrange] {$g_C$};
\fill[plateInk] (0,0) circle[radius=1.6pt] node[below right=1pt] {$m$};
\filldraw[draw=white,fill=plateGreen,line width=.55pt] (R) circle[radius=2.5pt]
  node[above=2.5pt,text=plateGreen!80!black] {$r$};
\filldraw[draw=white,fill=plateGreen,line width=.55pt] (Q) circle[radius=2.5pt]
  node[below=2.5pt,text=plateGreen!80!black] {$r'$};
\node[text=replayblue!90!black] at (-40,-39) {Closer to $g_B$};
\node[text=plateOrange!90!black] at (40,39) {Closer to $g_C$};
\end{tikzpicture}
\unskip\par
\end{minipage}

\section{Layerwise Diagnostics and Parameter-Update Checks}
\label{app:diagnostics}

\subsection{Layerwise Gradient Decomposition on Qwen3-30B-A3B}
\label{sec:probe}

To isolate placement on 32 two-option arithmetic questions, we remove sampling noise by normalizing over both answer tokens (\texttt{A} and \texttt{B}) and centering binary rewards by their expectation under the sampler. Both engines use the same frozen BF16 Qwen3-30B-A3B weights and expert choices, with the sampler rounding normalized MoE inputs to four bits in groups of 128 channels. Given the same decoded layer-40 tensor, $A$, $B$, $C$ and $F_{40}$ agree exactly on final logits, importance weights, loss, boundary derivatives and suffix query gradients.

\begin{figure}[!htbp]
\centering
\includegraphics[width=\linewidth]{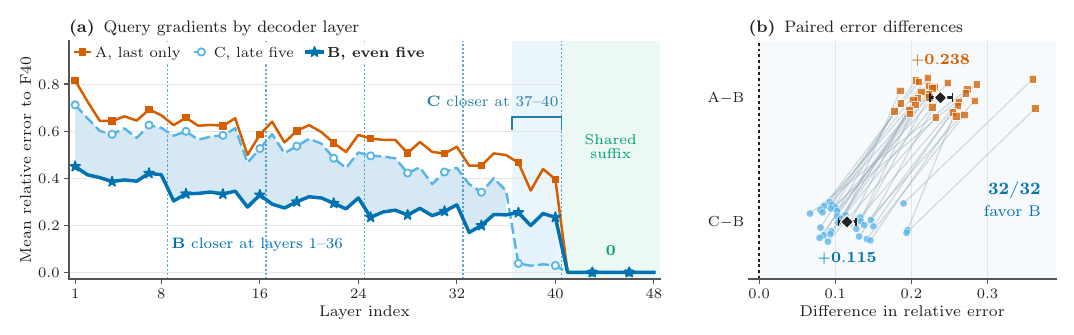}
\caption{\textbf{The best placement depends on which layers are measured.} (a) Mean relative error per query projection against dense replay $F_{40}$. Dotted lines mark the cuts in $B$. All three errors vanish in the shared suffix. (b) Errors use concatenated query gradients across layers 1--40. Gray lines link the two contrasts for each prompt. Positive differences favor $B$. Diamonds and whiskers give means and paired 95\% intervals.}
\label{fig:probe}
\end{figure}

\Needspace{8\baselineskip}
Clustering gives the lowest error at layers 37--40 on every question, yet spacing reduces mean error across the prefix from 0.370 to 0.255 (Figure~\ref{fig:probe}). Writing $g_i$ for the $F_{40}$ query gradient at layer~$i$ and $e_{X,i}=\|g_{X,i}-g_i\|_2/\|g_i\|_2$ shows how the squared reference norm weights each layer,
\[
 E_{\rm C}^2-E_{\rm B}^2 =
 \sum_{i=1}^{40} w_i\bigl(e_{{\rm C},i}^2-e_{{\rm B},i}^2\bigr),
 \qquad w_i=\frac{\|g_i\|_2^2}{\sum_{j=1}^{40}\|g_j\|_2^2}.
\]
Clustering restores the inputs to layers 37--40, which carry 32.5\% of the squared reference norm on average. On every question, the reduction in error that spacing achieves in earlier layers outweighs this local advantage.

\subsection{Single-Step SGD Updates at Identical Loss}
\label{app:sgd}

\begin{figure}[!htbp]
\centering
\includegraphics[width=\linewidth]{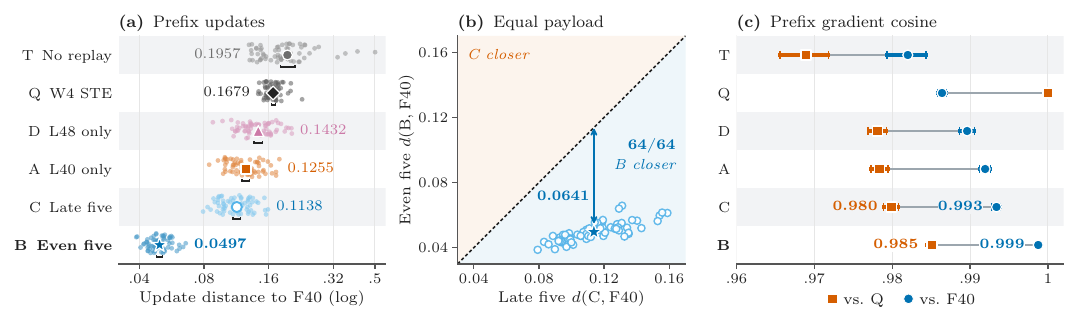}
\caption{\textbf{Anchor layout alters SGD updates at identical terminal states.} (a) Faint points show individual decoder--batch pairs. (b) At equal cost, spacing ($B$) beats clustering ($C$) against dense replay ($F_{40}$) in all 64 pairs. The arrow marks the mean distance reduction. (c) Prefix gradient cosine against $F_{40}$ and the weight-rounding STE ($Q$). Panels (a,c) show means and paired 95\% intervals. $T$ omits replay and $D$ restores only layer 48.}
\label{fig:cpu}
\end{figure}

For each of 64 independently initialized 48-layer decoders (width 16, simulated four-bit sampling), we draw an independent batch of 12 five-token prompts with four actions each. Fixing the layer-40 state, we measure FP32 prefix updates after one SGD step ($\eta=0.1$) in units of $\|u_{F_{40}}\|_2$. Spacing brings all 64 updates closer to dense replay than clustering does (Figure~\ref{fig:cpu}), with $Q$ denoting a straight-through reference for rounded weights.

\Needspace{6\baselineskip}
\subsection{Replay on Autoregressive Rollouts}
\label{sec:trajectory}

A B200 and an H100 independently sample at temperature one on the same 64 math and 64 coding prompts for each of Qwen4-35B-A3B, Nemotron~3 Nano 30B-A3B and Gemma~4 E4B-it. Each GPU sends actions and uncompressed BF16 anchors to its peer over NCCL, preserving the states bit for bit. We fix all 768 trajectories at 512 actions, including positions past EOS, and repeat the analysis with early stopping in Appendix~\ref{app:traceupdate}.

\subsubsection{Action Scores Under Cached and Parallel Execution}

Switching from cached decoding to parallel evaluation on the sampling GPU changes an action's log probability by $\log(p_{\rm same}/q)$. Moving the parallel pass to the peer adds $\log(p_{\rm peer}/p_{\rm same})$. These shifts can cancel before we take the absolute value, so two GPUs can have similar mean absolute errors $D$ across 512 actions even when their scores differ. The paired 95\% interval for $D_{\rm peer}-D_{\rm same}$ includes zero for every model and direction (Table~\ref{tab:trajectory}). Gemma~4 isolates the execution-mode shift because both parallel passes agree bit for bit on all action scores while differing from cached decoding. Across all 768 trajectories, the ratio $p_{\rm peer}/q$ exceeded the TIS cap on 387 actions under native recomputation, 12 under $R$ and none under $A$.

\begin{table}[!htbp]
\centering
\datatablesetup
\setlength{\tabcolsep}{1.3pt}
\renewcommand{\arraystretch}{1.16}
\begin{tabularx}{\linewidth}{L N{24pt} N{24pt} N{53pt} N{24pt} N{36pt} N{46pt} !{\hspace{2.5pt}} N{43pt} N{22pt} N{43pt} N{22pt} N{49pt}}
\toprule
 &\multicolumn{6}{c}{Action log-probability error ($10^3D$)}
 &\multicolumn{5}{c}{Reduction in gradient error (\%)}\\
\cmidrule(lr){2-7}\cmidrule(lr){8-12}
 &\multicolumn{3}{c}{Native recomputation}
 &\multicolumn{3}{c}{Replay on peer}
 &\multicolumn{4}{c}{Dense replay reference $F$}
 & Parallel\\
\cmidrule(lr){2-4}\cmidrule(lr){5-7}\cmidrule(lr){8-11}\cmidrule(lr){12-12}
Model & Same & Peer & Peer $-$ same & $R$ & $A{=}B{=}C$ & $R-B$
 & $A\to B$ & Wins & $C\to B$ & Wins & $C\to B$\\
\midrule
\rowstrajectory
\bottomrule
\end{tabularx}
\tbnote{Wins count trajectories favoring $B$ out of 128 per row. For $X\to B$, we report $100(1-\bar E_B/\bar E_X)$ with one SE ($\pm$) from 10,000 paired bootstrap draws stratified by domain. Blue marks reductions whose paired 95\% intervals exclude zero.}
\caption{\textbf{Layouts with identical action scores yield different gradients.} Starting from route replay ($R$, ordinary recomputation on Gemma~4), $A$ restores the terminal state while $B$ and $C$ add four spaced or clustered states. Gradient columns compare receiver query gradients against dense replay ($F$) and parallel recomputation on the source GPU.}
\label{tab:trajectory}
\end{table}

\subsubsection{Gradient Error Depends on the Reference}

We differentiate the mean negative log-likelihood (NLL) of the same actions. Since repeated suffix passes on Qwen4 and Gemma~4 can give different boundary derivatives at identical logits, we isolate the prefix Jacobian in Eq.~\eqref{eq:boundary} by supplying each GPU's own $F$ derivative to $A$, $B$ and $C$. Even with that derivative fixed, query gradients from repeated passes of $B$ differ by 1.1--1.3\% on average.

At fixed activation payload, spacing reduced query-gradient error on 726 of 768 trajectories against source dense replay (Table~\ref{tab:trajectory}). With parallel recomputation on that GPU as the reference, all six paired 95\% intervals for the placement effect include zero (Figure~\ref{fig:trajectory}d--f). Changing the reference can even reverse the ranking of $R$ and $B$. On Gemma~4 with B200$\to$H100 transfer, adding five anchors lowers error from 0.606 to 0.047 against dense replay and raises it from 0.019 to 0.540 against recomputation. Section~\ref{sec:cachecheck} compares both with cached generation, and Appendix~\ref{app:traceupdate} follows one AdamW step.

\subsection{Cached-Trajectory Protocol and Full-Model AdamW Checks}
\label{app:traceupdate}

Since 205 of 768 fixed-length trajectories continued past EOS, we repeated the analysis through the first stop. In all six model--direction comparisons, $B$ retained its advantage over $R$ on action scores and over $C$ on query gradients against source dense replay.

For the first math and code trajectory per model and source GPU (12 total), we took one offline AdamW step over the decoder, experts, final normalization and head with zero initial moments ($\eta=10^{-5}$, decay 0.01, $\beta=(0.9,0.95)$, $\epsilon=10^{-8}$). Global norm clipping at 1.0 was active throughout. On 11 trajectories, $B$ remained closer to $F$ than $C$ after clipping, the FP32 increment and BF16 writeback. On the remaining Gemma~4 code trajectory from B200, $C$ already had lower query-gradient error.

\subsection{Differentiating the Sampler and Comparing the Two Trainers}
\label{app:cachedchecks}

With actions fixed, we differentiate through prefill and decoding independently of replay. For Gemma~4 we use autograd on the original BF16 computation. For Qwen4 and Nemotron~3 Nano we retain fused inference kernels and rematerialize layer inputs to propagate vector--Jacobian products through time, including analytic derivatives of recurrent states and causal convolution buffers. We check states, scores, expert choices and nonzero cache derivatives at the relevant boundaries. Query projections span layers $4,8,\ldots,32$ on Qwen4, 6, 13, 20, 27, 34 and 43 on Nemotron, and 1--22 on Gemma.

Both directions use the same prompts, full-vocabulary sampling at temperature one and NLL through the first stop. We compare layouts within each protocol because the 512-action study uses the original text, whereas at 2K we restore task instructions, apply single-turn chat templates with reasoning disabled and reuse chat trajectories that stopped within 512 actions.

For each domain, model and direction we bootstrap prompts in pairs (10,000 draws), applying Bonferroni correction at 0.05 within each of three families. The 12 tests at 512 actions compare recomputation with $F$ and clustering with spacing against the cached sampler. At 2K, excluding four pilots per domain leaves 24 prompts per transfer for 12 tests of $C_{\rm fix}$ versus $B$ against the sampler and $R$ versus $B$ between trainers. Excluding two pilots per domain gives an overlapping set of 28 prompts for six full-model and four expert tests.

The recovery fractions in Figure~\ref{fig:recovery} use the first measurement on all 32 prompts per transfer, including pilots. With FP32 accumulation of the sampler's query gradients, recovery ranges from 82.2\% to 94.0\%. For responses over 1,024 tokens we compute the normalized distance between trainers (Section~\ref{sec:cachecheck}) on expert weights and average qualifying directions per nonpilot prompt. Mean distance falls in every expert layer on the same 14 Qwen4 and 10 Nemotron prompts, nine of the latter from code.

\paragraph{Calibrating anchor positions.}
We select four interior anchors on four B200 pilot trajectories per model by minimizing relative squared error in hidden states or local vector--Jacobian products. In a retrospective check, we restart H100 recomputation one to eight layers before state $i$ ($9\le i<b$), holding the trajectory and dense incoming derivative at layer $i+1$ fixed. Both state drift and relative input-gradient error are higher at eight than at one in all 284 matched trajectory--position pairs across the three models. Yet the latter falls in 227 of 1,988 adjacent comparisons. These positions share just four prompts. On 28 other prompts per direction, Gemma~4 forward calibration extends the longest segment from five layers to ten but beats spacing on 26 of 28 native-cache query gradients in each direction. A smaller common bound need not imply a smaller realized error.

\paragraph{A localized failure of recomputation.}
On a Gemma~4 coding prompt examined post hoc, an H100 sampled three actions including EOS. Across three B200 repetitions, median query-gradient error was 66.02 for recomputation and 0.059 for five anchors. Restoring just prompt token 117 at layer~20 before recomputing the remaining layers cut error to 0.166, whereas restoring every other position left error at 66.37 even as state error fell from 3.71\% to 1.78\%.

\subsection{DAPO Reward Coverage and Replay Protocol}
\label{app:dapo}

We rescore four Qwen3-30B-A3B-Base samples per question (temperature one), awarding one for a correct final boxed integer and zero otherwise. At 512 tokens, 186 of 252 responses are truncated and 13 of 63 groups have both rewards. We use 2,048-token prefixes: 34 groups qualify and extending to 4,096 changes no scores. We retain parse failures and the first stop token when present.

\paragraph{Qwen3 Base policy gradients.}
Each layout reuses BF16 states and expert indices, recomputes routing weights and differentiates the mean of Eq.~\eqref{eq:tis} over valid actions per question. $F_{40}$ uses the receiver's STE through layer~40. Norms include embeddings, experts and head unless noted. Bytes per input position exclude routes. We bootstrap 34 mixed questions in pairs (10,000 draws) for percentile intervals on mean differences and relative reductions.

\begin{table}[!htbp]
\centering
\datatablesetup
\setlength{\tabcolsep}{3pt}
\renewcommand{\arraystretch}{1.15}
\begin{tabularx}{\linewidth}{L N{32pt} N{42pt} N{42pt} N{42pt} N{42pt} N{76pt} N{48pt}}
\toprule
& & \multicolumn{4}{c}{\tbkey{Relative gradient error} (\%)}
& \multicolumn{2}{c}{\tbkey{Equal payload}}\\
\cmidrule(lr){3-6}\cmidrule(lr){7-8}
Parameters & $n$ & $R$ & $A$ & $C$ & $B$ & $C-B$ (pp) & $B$ wins\\
\midrule
\tbfocus
All parameters & 34 & 16.02 & 13.06 & 10.78 & \textcolor{replayblue}{\tbkey{1.79}} & \tbpair{+8.99}{2.33} & 34/34 \\
Without output head & 34 & 19.04 & 16.73 & 13.77 & 2.31 & \tbpair{+11.46}{2.88} & 34/34 \\
Prefix & 34 & 20.81 & 19.02 & 15.66 & 2.71 & \tbpair{+12.95}{3.14} & 34/34 \\
Prefix experts & 34 & 19.40 & 16.46 & 13.46 & 2.68 & \tbpair{+10.78}{2.66} & 34/34 \\
\tbsep
All, parsed pair & 27 & 16.75 & 12.54 & 10.84 & 1.73 & \tbpair{+9.11}{2.54} & 27/27 \\
\bottomrule
\end{tabularx}
\tbnote{$R$ replays routes alone. $A$ adds the terminal state. $C$ and $B$ add four earlier states clustered near the boundary or spaced across the prefix. $C-B$ includes one paired bootstrap SE. Only the first row is the primary comparison. The last row retains all four responses on questions with at least one correct and one incorrect integer answer, both parsed and stopped.}
\caption{\textbf{Full-parameter policy gradients and subgroup checks on DAPO.} All errors use dense prefix replay on the receiving H200 as the reference. The prefix comprises decoder layers 1--40. Removing the output head retains the embeddings.}
\label{tab:policy}
\end{table}

\FloatBarrier

\paragraph{Qwen4 policy gradients through the cache.}
For 16 DAPO questions per GPU, we keep the first response and draw three more (2,048-token cap). From action counts $T_i$ and unit-advantage mean gradients $\bar g_i$ we form $\sum_i T_i A_i\bar g_i/\sum_i T_i$ in FP32. The sampler differentiates through its cache with unit importance ratios. The receiver uses Eq.~\eqref{eq:tis}. We fix the layer-33 derivative and compare query gradients at layers $4,8,\ldots,32$ at 80\,KiB per position for both layouts.

\begin{table}[!htbp]
\centering
\datatablesetup
\setlength{\tabcolsep}{2.8pt}
\renewcommand{\arraystretch}{1.16}
\begin{tabularx}{\linewidth}{L N{33pt} N{32pt} N{32pt} N{32pt} N{32pt} N{32pt} N{32pt} N{73pt} N{30pt} N{39pt}}
\toprule
& & \multicolumn{3}{c}{\tbkey{Controls} (\%)}
& \multicolumn{3}{c}{\tbkey{Five states} (\%)}
& \multicolumn{2}{c}{\tbkey{Fixed derivative}} & \tbkey{Recovery}\\
\cmidrule(lr){3-5}\cmidrule(lr){6-8}\cmidrule(lr){9-10}\cmidrule(lr){11-11}
Transfer & Mixed & $R$ & $A$ & $F$ & $C$ & $C_{\rm fix}$ & $B$ & $C_{\rm fix}-B$ (pp) & Wins & $\rho$ (\%)\\
\midrule
B200$\to$H100 & 7/16 & 21.56 & 20.76 & 5.85 & 19.17 & 19.09 & 6.59 & \tbpositive{+12.49}{2.10} & 7/7 & 95.3 \\
H100$\to$B200 & 5/16 & 24.29 & 21.63 & 5.90 & 17.78 & 17.80 & 6.73 & \tbpair{+11.08}{1.58} & 5/5 & 95.5 \\
\bottomrule
\end{tabularx}
\tbnote{Each mixed question has both rewards among its four responses. $C_{\rm fix}$ uses the boundary derivative of $B$. Wins count lower error for $B$ than for $C_{\rm fix}$. Differences show one paired bootstrap SE. Recovery $\rho$ uses the mean errors in each row as in Figure~\ref{fig:recovery}. Blue requires at least six mixed questions and a positive lower bound after correction for two directions.}
\caption{\textbf{Qwen4 policy gradients against the sampler's cached backward pass.} Entries for $R$ through $B$ give relative error at eight query projections after combining the four response gradients with signed advantages. Only two questions have mixed rewards on both GPUs.}
\label{tab:signed}
\end{table}

For the reduction in error, 10,000 paired question resamples per direction give 97.5\% intervals of 8.31--17.60 points from B200 and 7.29--14.26 from H100 (95\% familywise coverage). We treat the H100 result as descriptive because five mixed questions fall below the minimum of six. Independent terminal derivatives shift the gaps by under 0.1 point. Spacing retains its advantage without importance weighting, with FP32 accumulation and on all seven comparisons with naturally stopped, parsed answers covering both outcomes.

\FloatBarrier
\Needspace{6\baselineskip}
\subsection{Online Training Protocols}
\label{app:online}

The 50- and 100-step INT3 studies use verl 0.10, vLLM 0.29 and a BF16 Megatron-Lite trainer ($10^{-5}$). The DAPO split contains 17,142 training and 256 validation prompts (seed~2026). The 100-step runs draw from the 17,134 training prompts that fit the 1,024-token input limit. Although the splits share no verbatim prompts, 16 validation prompts match training prompts after Unicode normalization (NFKC), case folding and whitespace removal. The 50- and 100-step studies retain all 256 questions.

\noindent\textbf{Synchronous training.} Figure~\ref{fig:longrun} uses eight B200s ($2\times10^{-6}$, TIS, R3, 4,096-token cap) and eight draws per AIME24 problem. The logs omit anchor locations and codec.

\noindent\textbf{INT3 rollouts at 50 and 100 steps.} Four H200s (NVL originally, SXM in the repeat) sample up to 4,096 tokens for four B200s using FP8 KV and codes 0--7 with FP16 minima and scales per 128 expert or 64 attention weights. We use a common loss denominator and validate at temperature 0.6 and top-$p$ 0.95. Only runs without replay use prefix caching. Finite-precision addition and subtraction in Eq.~\eqref{eq:aste} can make the substituted state differ slightly from the decoded state. We compare SC at step~50 of its 80-step run.

\noindent\textbf{Independent 150-step study.} Eight H200s use BF16 kernels with symmetric INT3 rounding ($-3$ to $3$) and FP8 cache rounding (E4M3, unit scale). Eight B200s train synchronously with AdamW ($10^{-5}$) and mean token loss per response. Both runs share 2,400 questions, group centering, TIS, R3 and sampling streams (seed~42). The DAPO split and single-draw temperature-one validation also differ from Table~\ref{tab:online50}.

\begin{figure}[H]
\centering
\includegraphics[width=\linewidth]{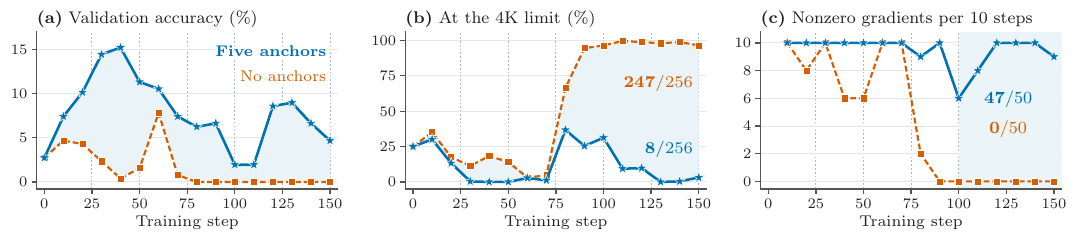}
\caption{\textbf{Replay preserves a gradient signal as accuracy declines.} (a,b) Replay scored 1.95\% at the prespecified step~100 and 4.69\% at step~150 versus zero at both steps without replay (95\% intervals for the gains 0.39--3.91 and 2.34--7.42 points, 10,000 paired resamples of 256 questions at fixed seed). Replay yielded 246 parseable answers at steps 40 and 150, yet correct answers fell from 39 to 12. At the step~130 rebound, median response length was 13 tokens. (c) Each point counts batches with nonzero policy gradients in ten steps. Over the last 50 steps the totals were 47 with replay and zero without.}
\label{fig:independent}
\end{figure}

\subsection{What Survives a Screen for Short or Repetitive Answers?}
\label{app:int3audit}

For each of two training shuffles we ran the zero- and five-anchor INT3 recipes for 100 steps from the same base model. We retained every response and scored one draw per validation question every ten steps. Our prespecified screen assigns zero credit to a correct response if it has at most 30 tokens, contains only a signed integer with optional answer formatting, or repeats a sequence of one to eight tokens at least ten times consecutively. The denominator stays at 256. Our prespecified criterion for persistence requires replay to improve both raw and screened accuracy on each of the two shuffles.

\begin{table}[H]
\centering
\datatablesetup
\renewcommand{\arraystretch}{1.15}
\begin{tabularx}{\linewidth}{N{31pt} N{32pt} *{6}{>{\centering\arraybackslash}X} N{49pt} N{49pt}}
\toprule
\multicolumn{2}{c}{\tbkey{Run}} &
\multicolumn{3}{c}{\tbkey{Correct} / 256} &
\multicolumn{3}{c}{\tbkey{Retained} / 256} &
\multicolumn{2}{c}{\tbkey{Retained in one arm}}\\
\cmidrule(lr){1-2}\cmidrule(lr){3-5}\cmidrule(lr){6-8}\cmidrule(lr){9-10}
Step & Seed & Zero & Five & $\Delta$ (pp) & Zero & Five & $\Delta$ (pp) & Five only & Zero only\\
\midrule
50 & 42 & 26 & 47 & $+8.20$ & 26 & 47 & $+8.20$ & 34 & 13 \\
50 & 123 & 20 & 18 & $-0.78$ & 0 & 0 & $0.00$ & 0 & 0 \\
\tbsep
90 & 42 & 0 & 44 & $+17.19$ & 0 & 43 & $+16.80$ & 43 & 0 \\
90 & 123 & 0 & 19 & $+7.42$ & 0 & 0 & $0.00$ & 0 & 0 \\
\tbsep
\tbfocus 100 & 42 & 0 & 55 & $+21.48$ & 0 & 55 & $+21.48$ & 55 & 0 \\
\tbfocus 100 & 123 & 0 & 12 & $+4.69$ & 0 & 0 & $0.00$ & 0 & 0 \\
\bottomrule
\end{tabularx}
\caption{\textbf{The step-100 advantage survives screening on one shuffle.} Zero and Five denote anchor counts. $\Delta$ gives Five minus Zero in percentage points. The final columns count questions where only one arm retains credit.}
\label{tab:int3audit}
\end{table}

At step~100 the mean advantage was \textbf{13.09 points} before screening (95\% interval 10.16--16.02) and \mbox{\textbf{10.74 points}} afterward (8.20--13.28). We resampled 256 questions jointly across arms and shuffles 10,000 times. The intervals describe uncertainty over questions conditional on these two shuffles. Neither control produced a parseable final answer. With replay the median response length was 875 tokens on seed~42 and six on seed~123. On the latter, 244 of 256 responses consisted of an answer alone, and the screened difference was zero. The two shuffles therefore failed the joint persistence criterion. Across the 11 evaluations with replay on seed~123, none of 2,816 responses repeated \texttt{assistant} ten times consecutively, a pattern seen in the interrupted run.

\noindent\textbf{What the screen misses.} Consider the first two step-100 gains on seed~42 in prompt-hash order. On the painted-cube problem the model correctly summed the three pairs of faces, $112+126+144=382$. On a geometry problem it derived $2\sqrt{5+\sqrt{5}}$ and then reported the target integer 5. Both answers passed the screen. Conversely, a concise correct solution can fail it.

\noindent\textbf{Restarts.} All runs restored model, Adam, scheduler, trainer RNG and data-loader state at step~50. We verified every training group against the expected shuffle. After infrastructure failures we reran two configurations from the base model. The seed-123 replay run used H200 SXM and an 8,192-token packing limit throughout. The seed-42 control adopted these settings at an extra restart from step~25. The other runs used 10,240 tokens and H200 NVL, except that seed~123 control switched to SXM at step~50. Packing and restarts can alter trajectories.

\subsection{Controlled Training and Paired Inference}
\label{app:closedloop}

All twelve INT3 runs used four H200 SXMs (vLLM, FP8 KV) and four B200s (Megatron-Lite, BF16), the same base weights, learning rate $10^{-5}$, 8,192-token packing limit, TIS cap two, R3 and no prefix caching. Training prompts matched by token IDs at each update within each shuffle. The original 185.5 GPU-hours include one failed launch and the partial BF16 reference (BF16 weights and cache). The controls added 48.83 GPU-hours. Replay token IDs agreed at least 99.8\% over 11,560 microbatches on the reporting rank. This check did not verify the decoded values or whether other ranks used them.

\begin{table}[!htbp]
\centering
\datatablesetup
\setlength{\tabcolsep}{2.2pt}
\renewcommand{\arraystretch}{1.12}
\begin{tabularx}{\linewidth}{L N{62pt} N{32pt} N{25pt} *{4}{N{42pt}} N{40pt} N{32pt}}
\toprule
\tbkey{Rollout} & \tbkey{Anchor} & \tbkey{KiB} & & \multicolumn{2}{c}{\tbkey{DAPO-val240} (\%)} & \multicolumn{2}{c}{\tbkey{DAPO-val256} (\%)} & \tbkey{AIME24} & \tbkey{Train} \\
\cmidrule(lr){5-6}\cmidrule(lr){7-8}
\tbkey{method} & \tbkey{layers} & /token & \tbkey{Step} & Screened & At cap & Raw & Screened & mean@4 & $k_3$ \\
\midrule
SC128 & --- & 0 & 60 & 6.11 & 15.0 & 5.86 & 5.73 & 1.11 & 3.531 \\
TIS + R3 ($N$) & --- & 0 & 60 & 8.33 & 26.7 & 9.90 & 7.94 & 2.50 & 1.896 \\
\textcolor{replayorange}{Clustered $C$} & 36--40 & 10.16 & 60 & 20.83 & 9.9 & 20.70 & 20.57 & 5.56 & 0.043 \\
\textcolor{replayblue}{Spaced $B$} & 8, 16, 24, 32, 40 & 10.16 & 60 & 16.81 & 29.4 & 16.15 & 16.15 & 5.56 & 0.960 \\
\tbsep
BF16 reference & --- & 0 & 50 & 47.08 & 5.0 & 46.48 & 46.48 & 19.17 & 0.0002 \\
\bottomrule
\end{tabularx}
\par\vspace{3pt}
\begin{tabularx}{\linewidth}{L N{28pt} *{2}{N{38pt} N{76pt} N{37pt}}}
\toprule
\tbkey{Paired contrast} & & \multicolumn{3}{c}{\tbkey{DAPO-val240} (pp)} & \multicolumn{3}{c}{\tbkey{AIME24 mean@4} (pp)} \\
\cmidrule(lr){3-5}\cmidrule(lr){6-8}
\tbkey{Screened accuracy} & \tbkey{Step} & $\Delta$ & 95\% CI & $p_{\rm Holm}$ & $\Delta$ & 95\% CI & $p_{\rm Holm}$ \\
\midrule
$B-\mathrm{SC128}$ (primary) & 60 & $+10.69$ & $[+7.50,\,+14.03]$ & 0.0004 & $+4.44$ & $[+0.28,\,+9.17]$ & 0.0832 \\
$B-C$ (primary) & 60 & $-4.03$ & $[-7.50,\,-0.69]$ & 0.0190 & 0.00 & $[-3.89,\,+3.33]$ & 1.0000 \\
$C-\mathrm{SC128}$ (supporting) & 60 & $+14.72$ & $[+11.11,\,+18.33]$ & \tbref{---} & $+4.44$ & $[+1.11,\,+8.61]$ & \tbref{---} \\
\tbsep
$B-N$ (follow-up) & 60 & $+8.47$ & $[+5.28,\,+11.81]$ & 0.0004 & $+3.06$ & $[-0.28,\,+6.67]$ & \tbref{---} \\
$C-N$ (follow-up) & 60 & $+12.50$ & $[+9.17,\,+15.97]$ & 0.0004 & $+3.06$ & $[-0.83,\,+7.50]$ & \tbref{---} \\
\tbsep
$B-\mathrm{SC128}$ (diagnostic) & 50 & $+14.44$ & $[+11.25,\,+17.92]$ & \tbref{---} & $+3.33$ & $[-0.56,\,+8.61]$ & \tbref{---} \\
$B-C$ (diagnostic) & 50 & $+0.14$ & $[-3.06,\,+3.34]$ & \tbref{---} & $-0.28$ & $[-2.50,\,+2.22]$ & \tbref{---} \\
\bottomrule
\end{tabularx}
\tbnote{All methods use TIS and R3. INT3 rows average shuffles 42, 123 and 2026; BF16 reached step~59 on 42 only. KiB/token counts anchors only. The cap is 4,096 tokens. AIME24 averages four screened draws per problem. Pointwise intervals use 10,000 paired question resamples. Holm families are the original two primary contrasts per benchmark and, separately, the two follow-up DAPO-val240 contrasts.}
\caption{\textbf{Online validation without prefix caching.} Both layouts exceed SC128 and $N$ on average on DAPO-val240. Both follow-up AIME24 intervals include zero.}
\label{tab:closedloop}
\end{table}

Every ten steps we score one DAPO and four AIME24 responses per question by integer match (screen in Appendix~\ref{app:int3audit}). Excluding 16 normalized training matches leaves 240 DAPO questions. We resample questions jointly across methods, steps and shuffles, doubling the smaller tail with ties in both and a plus-one correction. Intervals condition on these runs. The follow-up reused the replay arms and required both gains to reach one point with positive lower limits and Holm-adjusted $p<0.05$. Raw gains over $N$ were 6.39 and 10.56 points.

\noindent\textbf{Variation across shuffles.}
At step~60, the screened DAPO-val240 accuracy differences $B-\mathrm{SC128}$ were $-10.00$, $+24.58$ and $+17.50$ percentage points on shuffles 42, 123 and 2026, respectively. In the same order, $B-N$ was $+7.92$, $+2.50$ and $+15.00$ points, whereas $C-N$ was $+20.42$, $-2.92$ and $+20.00$ points.

\noindent\textbf{Sensitivity to prompt overlap.}
Keeping only ASCII letters and digits after normalization flags 19 additional possible matches. On the remaining 221 questions, the post hoc $B-\mathrm{SC128}$ gap is $+11.76$ points (95\% interval $+8.45$ to $+15.38$). The $B-C$ gap is $-3.32$ points ($-6.94$ to $+0.15$, adjusted $p=0.0694$). The replay gain is robust to this stricter filter, while the final ranking of layouts is more sensitive.

\FloatBarrier
\subsection{From Gradient Fidelity to Learning Across Updates}
\label{app:learning}

On eight H200s we trained Qwen3-30B-A3B-Base in BF16 with TIS and R3, sampling eight responses per DAPO question (16 questions per step, temperature one, 2,048-token cap). We averaged the loss over responses with leave-one-out advantages. We clipped the global gradient norm at one and used AdamW with a learning rate of $10^{-5}$, $\beta=(0.9,0.95)$ and weight decay of 0.01.

After four updates without replay we forked the FP32 weights and moments for seeds 42, 123 and 2026. Five Had-INT8 anchors (10,400 bytes per position) covered layers 36--40 ($C$) or every eighth layer through 40 ($B$). Dense replay used BF16 outputs at layers 1--39. All three shared the decoded layer-40 state, responses, routes and advantages. Losses and sampled log probabilities matched on all 248 active responses. Clipping was inactive and suffix gradients contributed at most 0.014\% of squared gradient error. Excluding the suffix and head in a post hoc check preserved the ordering.

\begin{table}[H]
\centering
\newcommand{\forkrows}{%
42 & 23.33 & 2.94 & 30.04 & 3.75 & 12.54 & 2.22 & 21.08 & 9.67 \\
123 & 24.87 & 2.82 & 31.25 & 3.85 & 13.82 & 3.19 & 18.73 & 9.43 \\
2026 & 7.50 & 2.04 & 10.11 & 2.82 & 6.37 & 1.62 & 14.67 & 8.68 \\
\tbsep
\tbfocus
\tbkey{Mean} & 18.57 & \apkey{2.60} & 23.80 & \apkey{3.47} & 10.91 & \apkey{2.35} & 18.16 & \apkey{9.26} \\%
}

\appdata
\begin{tabularx}{\linewidth}{L *{8}{N{39pt}}}
\toprule
& \multicolumn{2}{c}{\tbkey{Full gradient}} & \multicolumn{2}{c}{\tbkey{Expert gradient}} & \multicolumn{2}{c}{\tbkey{FP32 update}} & \multicolumn{2}{c}{\tbkey{BF16 update}}\\
\cmidrule(lr){2-3}\cmidrule(lr){4-5}\cmidrule(lr){6-7}\cmidrule(lr){8-9}
Seed & $C$ & $B$ & $C$ & $B$ & $C$ & $B$ & $C$ & $B$\\
\midrule
\forkrows
\bottomrule
\end{tabularx}
\tbnote{Relative $\ell_2$ errors (\%) against dense replay. Expert gradients cover layers 1--40. BF16 increments use FP32 subtraction.}
\caption{\textbf{The placement advantage survives AdamW and BF16 rounding in all three runs.} The reference uses the same straight-through derivative at the terminal anchor as both sparse layouts.}
\label{tab:fork}
\end{table}

On 256 held-out questions with near duplicates removed, four draws per question and seed gave 313 correct responses unique to $B$ and 318 unique to $C$ after one update ($-0.16$ points, 95\% interval $-1.69$ to $+1.30$). We resampled questions 10,000 times, keeping draws, branches, seeds and steps together. The intervals reflect variation across questions conditional on the three training histories.

We repeated warm-up from scratch and ran each branch for twenty updates. At the fork, spacing again cut mean gradient error from 15.23\% to 2.95\%. From step~6 branches drew their own responses on matched questions. Layer~40 kept its position and encoding while its value and loss diverged.

\begin{table}[H]
\centering
\newcommand{\branchrows}{%
1 & 5 & 36.95 & 37.37 & \tbpair{+0.42}{0.78} & 328 & 315 & --- \\
5 & 9 & 38.77 & 39.29 & \tbpair{+0.52}{0.89} & 348 & 332 & \tbpair{+0.10}{1.09} \\
10 & 14 & 39.58 & 38.90 & \tbpair{-0.68}{0.83} & 341 & 362 & \tbpair{-1.11}{1.10} \\
15 & 19 & 39.52 & 39.97 & \tbpair{+0.46}{0.91} & 333 & 319 & \tbpair{+0.03}{1.16} \\
\tbsep
\tbfocus
20 & 24 & 38.38 & 38.67 & \tbpair{+0.29}{0.92} & 362 & 353 & \tbpair{-0.13}{1.20} \\%
}

\appdata
\begin{tabularx}{\linewidth}{>{\centering\arraybackslash}X N{37pt} N{39pt} N{39pt} N{73pt} N{43pt} N{43pt} N{71pt}}
\toprule
\multicolumn{2}{c}{\tbkey{Updates}} & \multicolumn{2}{c}{\tbkey{Accuracy (\%)}} & \tbkey{Gap (pp)} & \multicolumn{2}{c}{\tbkey{Correct only with}} & \tbkey{Gap change}\\
\cmidrule(lr){1-2}\cmidrule(lr){3-4}\cmidrule(lr){5-5}\cmidrule(lr){6-7}\cmidrule(lr){8-8}
Branch & Total & $C$ & $B$ & $B-C$ & $B$ & $C$ & Since step 5 (pp)\\
\midrule
\branchrows
\bottomrule
\end{tabularx}
\tbnote{Each row compares 3,072 paired responses on the same 256 questions. Small type gives paired bootstrap standard errors over questions. The last column subtracts the gap at the first branch update.}
\caption{\textbf{Gains and losses nearly balance after twenty online updates.} Both branches started at 36.69\%.}
\label{tab:continuation}
\end{table}

\Needspace{4\baselineskip}
Relative to the common starting policy, $B$ gained 1.99 points (95\% interval $-0.13$ to $+4.07$) and $C$ gained 1.69 ($-0.42$ to $+3.84$) by step~24. Of 715 paired draws with different outcomes, $B$ won 362 and $C$ won 353. The gap was $+1.27$, $-5.18$ and $+4.79$ points for seeds 42, 123 and 2026, respectively. The pooled gap changed by $-0.13$ points from step~5 (95\% interval $-2.51$ to $+2.25$).

\section{Accounting for Replay Traffic and Decoder FLOPs}
\label{app:costs}

\subsection{Correction Data and Activation Payloads}
\label{sec:cap}

Figure~\ref{fig:traffic} counts the correction tensors supplied to the trainer per generated token. The sampler packs eight expert indices in each of 48 layers into 384 bytes per position. The trainer interface uses 16-bit indices (768 bytes). SC adds 128 pairs of 32-bit token IDs and log probabilities plus a support flag (1,025 bytes). Each Had-INT8 anchor adds 2,080 bytes. We exclude common fields, padding, record headers and weight synchronization. Whole-sequence traffic also depends on prompt length and how the tensors are transported.

For $T$ positions including the prompt and width $d$ divisible by 128, $m$ Had-INT8 and $n$ BF16 anchors require $T\,\frac{d}{128}\bigl(130m+256n\bigr)$ bytes including an FP16 scale per Had-INT8 group. Table~\ref{tab:ledger} gives the corresponding payloads before framing for Qwen3-30B-A3B. The 10.16\,KiB quoted for the default layout counts activations alone. The horizontal axis in Figure~\ref{fig:traffic}b adds the trainer's 768 bytes for R3 to the same 10,400 bytes.

\begin{table}[!htbp]
\centering
\appdata
\begin{tabularx}{\linewidth}{L rrrr}
\toprule
 & \multicolumn{3}{c}{\tbkey{Activation payload}} & \tbkey{With R3}\\
\cmidrule(lr){2-4}\cmidrule(lr){5-5}
Layout & B/128 channels & B/token & KiB/token & KiB/token \\
\midrule
2 BF16 & 512 & 8,192 & 8.000 & 8.750 \\
4 Had-INT8 & 520 & 8,320 & 8.125 & 8.875 \\
\tbfocus
\apkey{5 Had-INT8} & \tbkey{650} & \tbkey{10,400} & \apkey{10.156} & \tbkey{10.906}\\
3 BF16 & 768 & 12,288 & 12.000 & 12.750 \\
6 Had-INT8 & 780 & 12,480 & 12.188 & 12.938 \\
5 BF16 & 1,280 & 20,480 & 20.000 & 20.750 \\
48 BF16 & 12,288 & 196,608 & 192.000 & 192.750 \\
\bottomrule
\end{tabularx}
\tbnote{Each layer contributes 2,048 channels. The final column adds eight 16-bit route indices per layer for all 48 layers.}
\caption{\textbf{Five Had-INT8 states require fewer activation bytes than three BF16 states.} All entries are calculated from tensor shapes and data types for Qwen3-30B-A3B.}
\label{tab:ledger}
\end{table}

\FloatBarrier
\subsection{When Replay Eliminates Recomputation}

Let $f$ and $r$ denote the forward and backward decoder costs in FLOPs. Recomputing a fraction $\alpha$ of the forward pass costs $(1+\alpha)f+r$ in total. When each block fits in memory, replay saves $\alpha f$ FLOPs, a fraction $\alpha f/[(1+\alpha)f+r]$ of the total. For $r=2f$ and $\alpha=1/2$ the saving is one seventh. This calculation excludes sampling, communication, coding, the head and optimization. Anchors at layers 8, 16, 24, 32 and 40 give six blocks of eight layers, whereas clustering at layers 36--40 leaves a 36-layer first block that may itself require checkpointing. Table~\ref{tab:taxonomy} separates the information each method shares from the choice of checkpoint schedule.

\begin{table}[!htbp]
\centering
\appdata
\begin{tabularx}{\linewidth}{l L r}
\toprule
\tbkey{Method} & \tbkey{What the engines share or coordinate} & \tbkey{KiB/token}\\
\midrule
Bitwise execution~\cite{vllm2026bitwise,guo2026zeromismatch} & Arithmetic and reduction order & 0.00\\
TIS~\cite{yao2025tis} & Sampled-token probabilities in the common record & 0.00\\
Top-128 score centering~\cite{scorecentering2026} & Token indices and scores for the leading candidates & 1.00\\
Router replay~\cite{zheng2025r3} & Selected expert indices, eight per layer & 0.75\\
Dense BF16 replay~\cite{samplerreplay2026} & Hidden states after all 48 layers & 192.00\\
\tbfocus
\apkey{\method{}} & Five Had-INT8 states and their scales & \apkey{10.16}\\
\bottomrule
\end{tabularx}
\tbnote{Standalone payloads beyond tokens and sampled log probabilities at the trainer interface. R3 adds 0.75\,KiB to either replay scheme. Coordinating forward kernels leaves the backward precision and checkpoint schedule to the implementation.}
\caption{\textbf{What crosses the sampler--trainer boundary on Qwen3-30B-A3B.} Five Had-INT8 anchors take 5.3\% of the activation payload of dense BF16 replay.}

\label{tab:taxonomy}
\end{table}

\FloatBarrier
\Needspace{6\baselineskip}
\section{Additional Single-Seed Runs Under Quantized Rollouts}
\label{sec:controlled}

For these synchronous Qwen3-30B-A3B runs on matched GPUs, we report normalized effective sample size (ESS) and $k_3$ with its exponent clipped to $[-20,20]$.

\subsection{Countdown With Quantized Keys and Values}

Each step samples $12\times4$ responses (256-token cap) with FP8 attention, 4-bit expert weights, FP8 activations and 3-bit keys with 2-bit values (K3V2)~\cite{liu2024kivi}. Training uses BF16 master weights, R3 and optional top-256 SC~\cite{scorecentering2026}.

\begin{figure}[!htbp]
\centering
\includegraphics[width=\linewidth]{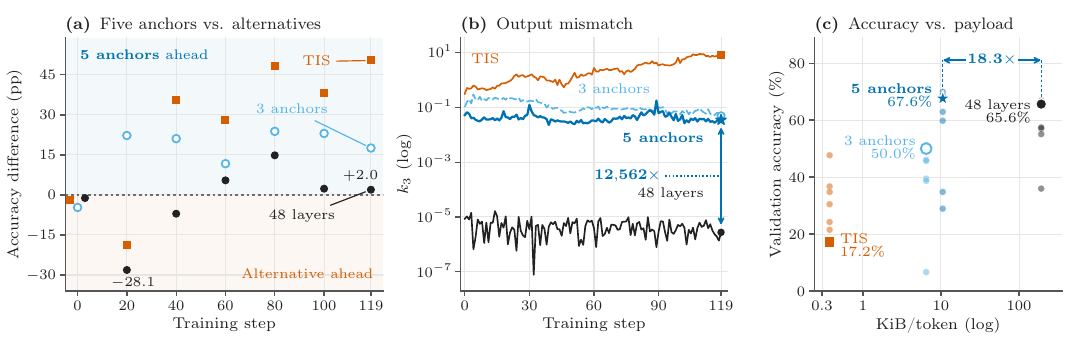}
\caption{\textbf{Five anchors finish two points ahead of full replay at 5.5\% of its payload.} All plotted runs use TIS and R3. (a) Accuracy gaps at seven evaluations. (b) Sampled-token discrepancy. (c) Accuracy versus payload including one byte per expert index. Large symbols mark step~119.}
\label{fig:pareto}
\end{figure}

\begin{table}[!htbp]
\centering
\appdata
\renewcommand{\arraystretch}{1.08}
\setlength{\tabcolsep}{1.9pt}
\begin{tabularx}{\linewidth}{L N{40pt}N{26pt}N{37pt}N{43pt} N{49pt}N{54pt} N{51pt}N{30pt}}
\toprule
& \multicolumn{4}{c}{\tbkey{Validation} (256 problems)} & \multicolumn{2}{c}{\tbkey{Four draws} ($n=64$)} & \multicolumn{2}{c}{\tbkey{Final step}} \\
\cmidrule(lr){2-5}\cmidrule(lr){6-7}\cmidrule(lr){8-9}
Method & Peak (\%) & Step & Last (\%) & Fall (pp) & Pass@4 (\%) & Mean@4 (\%) & $k_3$ & ESS \\
\midrule
\tbgroup{9}{No activation replay}
\tbin TIS & 47.7 & 20 & \apacc{8}{17.2} & \apdrop{24}{30.5} & 39.1 & 19.5 & 8.12\phantom{0} & 0.284 \\
\tbin TIS + SC & 62.5 & 80 & \apacc{9}{18.8} & \apdrop{35}{43.8} & 39.1 & 22.7 & 1.07\phantom{0} & 0.834 \\
\tbin SC & 61.3 & 100 & \apacc{20}{43.4} & \apdrop{14}{18.0} & 60.9 & 43.4 & 0.301 & 0.927 \\
\tbsep
\tbgroup{9}{Activation replay}
\tbin 3 anchors + TIS & 51.2 & 60 & \apacc{23}{50.0} & \apdrop{1}{1.2} & 64.1 & 51.2 & 0.049 & 0.961 \\
\tbin 5 anchors + TIS + SC & 49.2 & 119 & \apacc{23}{49.2} & \apdrop{0}{0.0} & 70.3 & 51.2 & 0.061 & 0.960 \\
\tbin \apkey{5 anchors + TIS} & 69.9 & 80 & \apacc{31}{\tbkey{67.6}} & \apdrop{2}{2.3} & 82.8 & 67.2 & 0.035 & 0.966 \\
\tbin 48 BF16 states + TIS & 66.8 & 40 & \apacc{30}{\underline{65.6}} & \apdrop{1}{1.2} & 82.8 & 67.6 & $2.75\times10^{-6}$ & 1.000 \\
\bottomrule
\end{tabularx}
\tbnote{All runs use R3. Configuration search reused the first 64 validation seeds. Blue shows step-119 accuracy and orange shows the drop from peak.}
\caption{\textbf{Countdown under K3V2.} Five anchors and full replay tie on pass@4 and differ by 0.4\,pp on mean@4.}
\label{tab:severe_pareto}
\end{table}

In 160-step K3V3 runs, TIS with R3 was more accurate despite lower $k_3$ with five anchors.

\clearpage
\subsection{Validation Accuracy Under Bitwise Consistency}

\begin{figure}[!htbp]
\centering
\includegraphics[width=\linewidth]{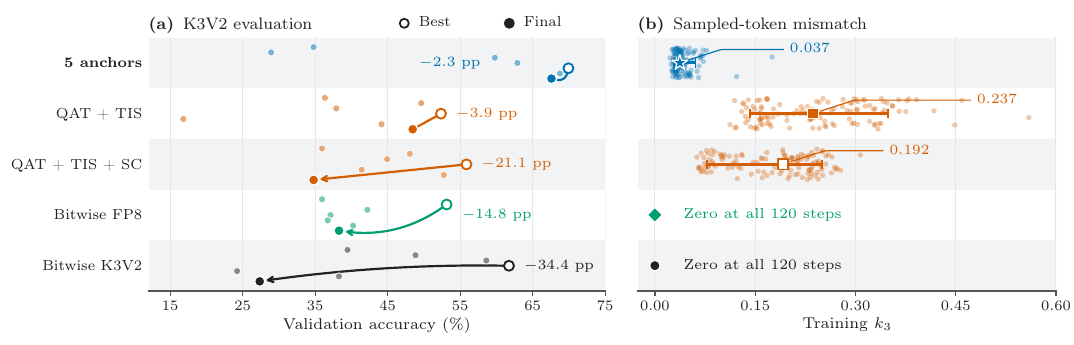}
\caption{\textbf{Both bitwise runs lose accuracy despite zero sampled-token discrepancy.} (a) Seven K3V2 evaluations per row, ordered from top to bottom. Arrows connect the best observed accuracy to the final accuracy. (b) Training $k_3$ over 120 steps, with medians and 10th--90th percentiles.}
\label{fig:bitwise}
\end{figure}

We evaluate all runs with greedy W4A8 + K3V2 decoding (Figure~\ref{fig:bitwise}, Table~\ref{tab:bitwise_qat}). The bitwise runs share a seed, prompt order, optimizer and 256-token cap. Both maintain $k_3=0$ and normalized effective sample size (ESS) of one throughout. Expert and cache precision vary together, so their separate effects remain unknown.

\begin{table}[!htbp]
\centering
\appdata
\renewcommand{\arraystretch}{1.08}
\begin{tabularx}{\linewidth}{L N{43pt}N{35pt}N{44pt} N{47pt} N{56pt} N{46pt}}
\toprule
& \multicolumn{4}{c}{\tbkey{Validation} (256 problems)} & \multicolumn{2}{c}{\tbkey{Final training step}}\\
\cmidrule(lr){2-5}\cmidrule(lr){6-7}
Training method & Peak (\%) & Step & Last (\%) & Fall (pp) & $k_3$ & ESS \\
\midrule
\tbin \apkey{5 anchors + TIS + R3} & 69.9 & 80 & \apacc{31}{\tbkey{67.6}} & \apdrop{2}{2.3} & \tbnum{00.000}{0.035} & 0.966\\
\tbsep
\tbgroup{7}{Quantization-aware training (QAT)}
\tbin QAT + TIS + R3 & 52.3 & 60 & \apacc{22}{\underline{48.4}} & \apdrop{3}{3.9} & \tbnum{00.000}{0.355} & 0.804\\
\tbin QAT + TIS + SC + R3 & 55.9 & 60 & \apacc{16}{34.8} & \apdrop{17}{21.1} & \tbnum{00.000}{0.191} & 0.936\\
\tbin QAT without corrections$^{*}$ & 58.6 & 20 & \apacc{13}{27.3} & \apdrop{25}{31.2} & 13.011 & 0.508\\
\tbsep
\tbgroup{7}{Bitwise consistency}
\tbin Bitwise FP8 & 53.1 & 20 & \apacc{18}{38.3} & \apdrop{12}{14.8} & \tbnum{00.000}{0\phantom{.000}} & 1.000\\
\tbin Bitwise W4A8 + K3V2 & 61.7 & 60 & \apacc{13}{27.3} & \apdrop{28}{34.4} & \tbnum{00.000}{0\phantom{.000}} & 1.000\\
\bottomrule
\end{tabularx}
\tbnote{$^{*}$Training stopped at step 97 after evaluation at step 80. All other runs continue through step 119. Colors follow Table~\ref{tab:severe_pareto}.}
\caption{\textbf{Countdown accuracy under a common K3V2 evaluation.} Five anchors with TIS and R3 yield the highest final accuracy among these runs (67.6\% at step~119).}
\label{tab:bitwise_qat}
\end{table}

\noindent\textbf{What exact agreement certifies.}
For both bitwise runs the trainer assigns the sampler's probability to each observed action, so the importance ratios stay at one even as the policy changes. The FP8 run peaks at step~20 and the W4A8 run at step~60. Their subsequent declines show why agreement within an update and accuracy across updates should be evaluated separately. The recorded probabilities cannot establish whether the two engines would produce the same parameter gradients. A comparison of backward passes would require a common set of weights, responses and loss inputs, as in Section~\ref{sec:policycheck}.

\clearpage
\subsection{Late Training Behavior on MATH With a 4,096-Token Budget}
\label{sec:production}

\begin{figure}[!htbp]
\centering
\includegraphics[width=\linewidth]{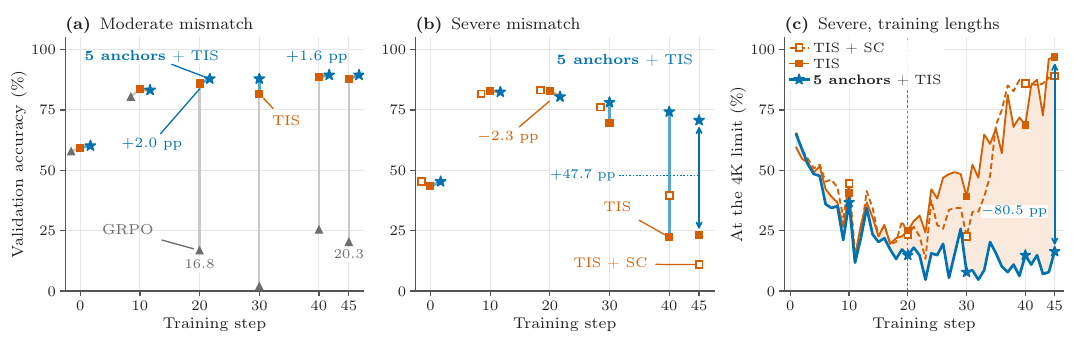}
\caption{\textbf{The late MATH accuracy gap was wider under severe quantization.} (a,b) Each group compares runs at one of six evaluations. Labels compare five anchors plus TIS with TIS alone in percentage points. Some points are offset horizontally for legibility. (c) Fraction of training responses at the 4,096-token limit at each of 45 steps under severe quantization.}
\label{fig:mlite}
\end{figure}

On MATH~\cite{hendrycks2021math} we compare TIS with and without five anchors on eight H100 GPUs ($\eta=10^{-5}$). The vLLM sampler uses two-way tensor parallelism, an FP8 cache and simulated weight rounding, sending masked states through shared host memory to a BF16 Megatron-Lite trainer with two-way tensor, four-way context and eight-way expert parallelism. With 3-bit expert weights in both settings, moving from groups of 64 with 4-bit attention to groups of 128 with 3-bit attention widened the final accuracy gap from 1.6 to 47.7 points (Figure~\ref{fig:mlite}). Under severe quantization the gap opened after step~20 as more TIS training responses reached the length limit (Table~\ref{tab:mlite_4k}). The logs lack validation truncation rates.

\begin{table}[!htbp]
\centering
\appdata
\renewcommand{\arraystretch}{1.08}
\setlength{\tabcolsep}{2.15pt}
\begin{tabularx}{\linewidth}{L *{5}{N{28pt}} N{43pt}N{34pt}N{44pt} N{32pt}N{33pt}}
\toprule
& \multicolumn{5}{c}{\tbkey{Validation accuracy (\%)} by step} & \multicolumn{3}{c}{\tbkey{Training responses}} & \multicolumn{2}{c}{\tbkey{Training $k_3$}}\\
\cmidrule(lr){2-6}\cmidrule(lr){7-9}\cmidrule(lr){10-11}
Method & 0 & 20 & 30 & 40 & 45 & Score (\%) & Tokens & Limit (\%) & Step 1 & Step 45\\
\midrule
\tbref{TIS + SC128$^{*}$} & \apacc{21}{45.3} & \apacc{38}{83.2} & \apacc{35}{76.2} & \apacc{18}{39.5} & \apacc{5}{10.9} & 23.2 & 3,879 & \apdrop{31}{89.1} & 0.278 & \tbnum{00.00}{3.10}\\
\tbsep
TIS & \apacc{20}{43.4} & \apacc{38}{82.8} & \apacc{32}{69.5} & \apacc{10}{22.3} & \apacc{11}{23.0} & 34.4 & 4,049 & \apdrop{34}{96.9} & 0.284 & 11.04\\
\apkey{5 anchors + TIS} & \apacc{21}{45.3} & \apacc{37}{80.5} & \apacc{36}{78.1} & \apacc{34}{74.2} & \apacc{33}{\tbkey{70.7}} & 72.0 & 1,887 & \apdrop{6}{\tbkey{16.4}} & 0.092 & \tbnum{00.00}{0.59}\\
\bottomrule
\end{tabularx}
\tbnote{$^{*}$Different fused kernels. Blue shows validation accuracy on 256 problems. Score averages the last ten training steps. Tokens and Limit (\%) refer to step~45.}
\caption{\textbf{MATH under severe simulated quantization.} Validation accuracy diverges sharply after step~20.}
\label{tab:mlite_4k}
\end{table}

\section{Activation Replay with REINFORCE-K}
\label{app:rk}

We tested REINFORCE-K~\cite[Eq.~8]{hu2026reinforcek} under the synchronous INT3 protocol of Appendix~\ref{app:closedloop} (six runs, 109.5 GPU-hours). We averaged the reward term within each response and then across responses, and the squared log-ratio penalty across tokens ($\beta=10^{-3}$). TIS used a common denominator rather than each response's length.

\begin{table}[H]
\centering
\appdata
\begin{tabularx}{\linewidth}{L N{74pt} N{46pt} *{3}{N{42pt}} N{48pt} N{53pt}}
\toprule
& \multicolumn{2}{c}{\tbkey{Activation replay}} & \multicolumn{3}{c}{\tbkey{Screened hits by shuffle} (of 240)} & \multicolumn{2}{c}{\tbkey{Mean accuracy} (\%)}\\
\cmidrule(lr){2-3}\cmidrule(lr){4-6}\cmidrule(lr){7-8}
\tbkey{Loss} & Layout & KiB/token & 42 & 123 & 2026 & Raw & Screened\\
\midrule
TIS & None ($N$) & 0 & 0 & 54 & 6 & 10.42 & 8.33\\
TIS & \textcolor{replayblue}{Spaced ($B$)} & 10.16 & 19 & 60 & 42 & 16.81 & 16.81\\
TIS & \textcolor{replayorange}{Clustered ($C$)} & 10.16 & 49 & 47 & 54 & 20.97 & 20.83\\
\tbsep
REINFORCE-K & None & 0 & 0 & 0 & 0 & 0.00 & 0.00\\
REINFORCE-K & \textcolor{replayorange}{Clustered} & 10.16 & 57 & 0 & 0 & 10.00 & 7.92\\
\bottomrule
\end{tabularx}
\caption{\textbf{DAPO-val240 at step~60.} TIS results are from Table~\ref{tab:closedloop}. All runs use R3. Clustered replay uses layers 36--40.}
\label{tab:rk}
\end{table}

With REINFORCE-K, replay raised screened accuracy by 7.92 points (paired 95\% CI 6.11--9.72 for these shuffles). All 57 gains came from shuffle~42. On shuffle~2026, the screen excluded all 15 correct answers ($\leq 30$ tokens).

\end{document}